\documentclass[11pt]{article}
\usepackage[secnum]{cmpreprint}    
\usepackage{mymacros}              

\usepackage{xcolor}

\title{\normalfont \sc Neural Measure Spaces for Bayesian Inverse Problems\\ in Infinite Dimensions}
\author{%
\begin{tabular}{@{}l@{\hspace{0.75in}}l@{}}
 Georgios Arampatzis$^{1, 2}$    & {\small \normalfont\sc  georgios.arampatzis@uoc.gr}\\
 Masoumeh Dashti$^{3}$          & {\small\normalfont\sc 
  m.dashti@sussex.ac.uk}\\
 Stylianos Katsarakis$^{2}$     & {\small\normalfont\sc s.katsarakis@iacm.forth.gr}\\
 Charalambos Makridakis$^{3, 2}$ & {\small\normalfont\sc  c.makridakis@sussex.ac.uk}
\end{tabular}}
\address{$^{1}$ DMAM, University of Crete, Greece\\
         $^{2}$ IACM, Foundation for Research and Technology -- Hellas, Greece\\
         $^{3}$ MPS, University of Sussex, United Kingdom}
\shortauthors{G. Arampatzis, M. Dashti, S. Katsarakis, and C. Makridakis}
\shorttitle{Neural Measures for Bayesian Inverse Problems}

\begin{document}
\maketitle

\begin{abstract}
In this work we introduce neural measure spaces generated by neural operators, and
we use them to approximate probability measures on infinite-dimensional spaces
arising in Bayesian inverse problems for partial differential equations with random
field parameters. Neural measures   are parametrised
families of probability measures obtained as push-forwards of a reference measure
through neural network maps. When the random input is itself a function, the
networks are replaced by neural operators, which are viewed   as a tool 
of learning functions between infinite-dimensional spaces. The resulting 
neural measure spaces are defined independently of the specific equation, loss or
surrogate, and can be used as general approximation spaces of probability measures.
We show that they are expressive enough, and that estimates for function learning in
infinite dimensions provide error control in Wasserstein distances. As a key application, we consider the Bayesian framework for inverse problems: an appropriate functional of the forward problem is minimised over the neural
measure space, without solver data, and the resulting neural measure provides a
surrogate for the likelihood. We estimate the error of the corresponding
posteriors in terms of the training loss.
The neural measure spaces are independent of the specific problem, and can be
used in other inference tasks.
\end{abstract}



\section{Introduction}\label{Se:1}

\subsection{Problem formulation and approach}\label{SSe:1.1}

Our aim is to design systematically algorithms for Bayesian inverse problems
for mathematical models governed by partial differential equations. In such
problems the data of the model, coefficients, sources or forcing terms, may
depend on a finite number of random parameters, but in the more general case
they are random fields. The objects of interest are probability measures on
infinite-dimensional spaces: the laws of the corresponding states and, when
the parameters are random fields, the prior and the posterior themselves. To
design approximate solvers for the forward system, the resulting
approximations of the likelihood, and samplers for the posterior, we therefore
need approximations of spaces of probability measures in infinite dimensions. Our approach is to construct such
approximations based on neural networks, and to treat the resulting
\emph{neural measure spaces} in a similar fashion as finite element spaces:
they are defined, in principle,  independently of a specific equation, loss or algorithm, and
a general methodology built on them delivers, depending on the problem at
hand, different algorithmic outputs.

In this work we consider \emph{neural measures}, i.e., parametrised families of
probability measures on infinite-dimensional spaces induced by neural networks
with random input. With the aim of approximating the law of the solution of
random differential equations,
\begin{equation}\label{eq:RPDE:abstract}
  \mathscr{A}_\xi u(\cdot;\xi) = \mathscr{F}_\xi, \qquad \xi\sim\gamma ,
\end{equation}
such neural measures were introduced in \cite{ArampatzisKM:neuralmeasures},
where the random parameter $\xi$ took values in a finite-dimensional set
$\Xi\subset\R^{d_{\text{ran}}}$, its law $\gamma$ was assumed to be known, and
the quantity to be approximated was the law $\nu_u=\pushforward{U}{\gamma}$ of
the solution map $U(\xi)=u(\cdot;\xi)$. The neural measure spaces introduced
there are not tied to the forward problem: they can be used as approximation
spaces of probability measures in a broad range of uncertainty quantification
problems, including inverse problems.

An important case arising in several applications is when the random parameter
is itself a function: $\xi$ is a random coefficient, source or forcing term,
$\Xi$ is a separable Banach space of functions, and $\gamma$ is a probability
measure on $\Xi$. This case requires neural measure spaces whose random input
is infinite-dimensional. When the number of parameters is finite, standard
neural network functions suffice to define these spaces, as in
\cite{ArampatzisKM:neuralmeasures}. When the parameter is a function, the neural
network functions generating the spaces of approximate probability measures need
to be replaced by neural operators, regarded here as a tool for approximating functions between infinite-dimensional spaces, \cite{LoulakisMakridakis:2026}. Our objective in
this paper is twofold: first, to construct neural measure spaces in this
setting, and second, to show how these spaces can be used in combination with
the Bayesian framework for inverse problems in infinite dimensions
\cite{Stuart_ActaNum:2010,Dashti_Stuart2017}.

\subsubsection*{Neural measure spaces based on neural operators}

When $\Xi$ is infinite-dimensional, the networks which generate a neural measure
must act on functions. Neural operators \cite{lu2021learning, Stuart_NOper_JMLR:24,
kovachki_Stuart2024operatorl_review} provide such maps. They are typically employed
as approximations of solution operators of differential equations, a task in which
high accuracy is required at a cost which should be competitive to that of classical
solvers. Our use of neural operators is different. We view a neural operator simply
as an element of a discrete space of functions defined on an infinite-dimensional
domain, in the spirit of the function learning framework,  
\cite{LoulakisMakridakis:2026}, and we use such spaces to
define parametrised families of probability measures
\begin{equation*}
  \VV_\NN^*=\lrr{\pushforward{X_\theta}{\gamma}:\ X_\theta\in\VV_\NN}\subset\PPP(\HH),
\end{equation*}
where $\VV_\NN$ is a class of neural operators $X_\theta:\Xi\to\HH$ and $\HH$ is the
space where the solutions take values. In the terminology of
\cite{Makridakis_notes:2026} these are \emph{static} neural measure spaces:
push-forwards of a fixed reference measure through parametrised maps; the reference
measure is now a measure on a space of functions.

It is to be emphasised that these spaces are defined independently of the
specific equation, of the loss functional, and of the surrogate model considered
in this paper. They are approximation spaces for probability measures on $\HH$,
to be assessed through their approximation properties, in the same way as finite
element spaces are assessed as approximation spaces for functions. The resulting
methods depend on two fundamental choices: the neural measure space, and the
loss functional to be minimised and, through it, the distance (or divergence)
used to compare probability measures
\cite{ArampatzisKM:neuralmeasures,Makridakis_notes:2026}. Different choices lead
to different algorithms. To our knowledge this is a new use of neural operators,
and we believe that the formulation of these spaces has the potential to be
valuable beyond the application considered herein. In \Cref{Se:3} we show that
the spaces are dense in the appropriate Wasserstein space, and we relate the
approximation of measures in $\VV_\NN^*$ to function learning in infinite
dimensions \cite{LoulakisMakridakis:2026}, which yields error control in
Wasserstein distances.

\subsubsection*{A  Bayesian framework}

This framework can be used for the numerical solution of inverse problems in the
Bayesian setting \cite{Stuart_ActaNum:2010,Dashti_Stuart2017}. Given observations
\begin{equation}\label{eq:obs:intro}
  y = \Obs\big(U(\xi)\big)+\eta, \qquad \eta\sim N(0,\Gamma),
\end{equation}
of the solution through a bounded linear observation operator $\Obs:\HH\to\R^J$, and
a prior $\gamma$ on $\Xi$, the solution of the inverse problem is the posterior
measure $\gamma^y$ on $\Xi$. Sampling the posterior requires many evaluations of the
likelihood, each of which involves a solution of the differential equation. Our
approach is to approximate the law of the solution of the forward problem by a
neural measure. One choice, adopted in \cite{ArampatzisKM:neuralmeasures} and
discussed in detail herein, is to train the neural measure by minimising a
residual-based loss: the squared Wasserstein distance of the law of the residual
from the Dirac mass at the origin. This loss reduces to an $L^2(\gamma)$ norm of
the residual and requires no solver data. Other losses, based on different
distances between probability measures or adapted to the structure of the
underlying equation, can be used within the same spaces. The trained neural
measure then provides a surrogate for the likelihood. The training does not
depend on the observations; it is performed once, and the surrogate can be used
for different data sets.

We note that the algorithm resulting from these choices shares certain aspects
with existing surrogate approaches based on physics-informed operator learning;
see the discussion below. Our purpose is not to propose a new surrogate model as
such, but to introduce the neural measure spaces, to show how they enter the
Bayesian problem, and to derive estimates for the error of the resulting
posteriors in terms of the training loss. The use of these spaces in connection
with other loss functionals, and the development of other neural measure spaces,
will be pursued in future work.

\subsubsection*{Results}

The plan outlined above is implemented in the following sections. In particular:
\begin{itemize}
\item We define neural measure spaces generated by neural operators, i.e., by neural
networks acting on a finite-dimensional discretisation $\Enc_m(\xi)$ of the
random field. Two classes of such spaces are considered, fully network-based and
of Galerkin type (\Cref{Se:3}).
 
\item We show that approximation in these spaces is controlled by a function learning
problem in infinite dimensions, and thus the estimates of
\cite{LoulakisMakridakis:2026}, which require no structural assumption on the class
of operators, yield estimates in Wasserstein distance
(\Cref{prop:function:learning}). Furthermore, we show that the spaces are dense in
$\PPP_2^\gamma(\HH)$ with respect to $W_2$ for Gaussian reference measures
(\Cref{thm:density}).
\item In the Bayesian setting we distinguish between the posterior on the parameter,
$\gamma^y$, and the posterior on the state, $\nu^y=\pushforward{U}{\gamma^y}$, and we
observe that the latter has an explicit density with respect to $\nu_u$
(\Cref{lem:state:posterior}). Thus, for quantities of interest depending on the
parameter only through the solution, the surrogate is determined by the neural
measure alone and its error is controlled by a Wasserstein distance between laws
(\Cref{thm:measure:level}).
\item For the posterior we show that the training loss controls the error
in the Hellinger distance (\Cref{thm:error:transfer}).

 
\end{itemize}

\subsubsection*{\it Previous works}

Neural measures for random differential equations with finitely many random
parameters were introduced in \cite{ArampatzisKM:neuralmeasures}. The formulation of
generative models through neural measure spaces, organised by levels of
approximation, and the corresponding analysis through the liminf--limsup framework
are discussed in \cite{Makridakis_notes:2026}, where the static and the flow-based
cases are distinguished. The estimates and the convergence analysis for function
learning in infinite dimensions (operator learning) which we use are from
\cite{LoulakisMakridakis:2026}.

Neural operators were developed in \cite{Chen_Chen:1995, lu2021learning,
li2020fourier, Stuart_NOper_JMLR:24}, see also
\cite{kovachki_Stuart2024operatorl_review} and its references. Neural operators were used in generative models on function spaces, trained from
samples of the target measure, in
\cite{RahmanEtAl:GANO2022, LimEtAl:DDO2025, KerriganEtAl:FFM2024}; see also
\cite{Katsoulakis2025} for a probabilistic formulation of operator learning in
connection with foundation models of differential equations. In our setting samples of the target measure are not used and the neural measure is
trained through the equation.

Replacing the forward map by a cheaper approximation is a classical approach in
Bayesian inversion, see \cite{MarzoukNajmRahn:2007, MarzoukXiu:2009, LiMarzouk:2014}.
The effect of such approximations on the posterior, in the infinite-dimensional
setting, was analysed in \cite{CotterDashtiStuart:2010}, see also
\cite{Dashti_Stuart2017}. Most neural surrogates for Bayesian
inversion are formulated for a finite, and typically small, number of parameters;
when the unknown is a field, it is represented by a fixed number of terms of an
expansion. In this setting, physics-informed surrogates trained without solver data
were combined with sampling methods in \cite{JiaoYanHarlimLu:2024}. In
\cite{DeveneyMuellerShardlow:2023} a physics-informed surrogate is trained with a
residual loss weighted by an approximate posterior, and convergence of the resulting
posterior in the Hellinger distance is shown as the loss tends to zero. In \cite{JimenezBeltranTVZ:2026} the surrogate is equipped with an approximation of
its own uncertainty, and a short run of delayed-acceptance sampling with the full
model is used to assess the surrogate posterior.

Surrogates which act on field parameters involve, in one form or another, neural
operators. In \cite{Stuart_NOper_JMLR:24} a neural operator is trained on pairs of
initial vorticities and corresponding solutions of the Navier--Stokes equations,
computed by a numerical solver; the trained operator then yields an approximate
likelihood. Neural operator surrogates within Markov chain Monte Carlo methods
were further considered in
\cite{CaoOLearyRoseberryGhattas:2025, MajeeEtAl:MCMCNet2024}.  Physics-informed
operator learning \cite{WangWangPerdikaris:2021, LiZhengEtAl:PINO2024} avoids the use
of solver data. A different approach is taken in \cite{LimEtAl:DDO2025}, where a conditional
score-based model, trained on pairs of parameters and observations computed with a
solver, samples the posterior directly. Networks which provide the coefficients of an approximation in a fixed
finite-dimensional space were considered in \cite{ArampatzisKM:neuralmeasures},
where the Galerkin-type neural measures were introduced, and, e.g., in
\cite{ChawlaHongLeeLee:2026, QiuDahmenChen:2025}. In
\cite{ChawlaHongLeeLee:2026} the training is through the residual of the
discrete weak formulation, while in \cite{QiuDahmenChen:2025} the space is spanned by a reduced basis and the loss is a least-squares
functional of a first-order system, equivalent to the error for elliptic
problems. Other related works
include \cite{Yang_2021, meng2022learning, yang2020physics,
AkyildizGirolamiStuartVadeboncoeur:2024} and  \cite{Psaros:2023, NelsenYang:2025} for related 
reviews.

\subsubsection*{Outline}
{In \Cref{Se:3} we introduce the static neural measure spaces generated by neural
operators and discuss their properties, independently of the Bayesian problem.
\Cref{Se:2} is devoted to the Bayesian inverse problem with a random field parameter
and to the posteriors and state posteriors. In \Cref{Se:4} we describe the training,
we define the surrogate posteriors and we derive the error estimates. \Cref{Se:5}
describes the algorithms and \Cref{Se:6} the numerical experiments. 
}

\section{Neural measure spaces generated by neural operators}\label{Se:3}

In this section we introduce the neural measure spaces which will be used in the
sequel. The discussion is independent of the differential equation and of the
Bayesian problem considered in the sequel.

\subsection{Setting and definition}\label{sec:NM:def}

Let $\Xi$ be a separable Banach space, the space of inputs, and let $\gamma$ be a
Borel probability measure on $\Xi$, the \emph{reference measure}. Let $\HH$ be a
separable Hilbert space, the space of outputs. Following
\cite{LoulakisMakridakis:2026}, the role of the neural network space is played by a
class $\VV_\NN$ of Borel maps $X_\theta:\Xi\to\HH$, the \emph{neural operators},
determined by a given architecture and a finite number of parameters
$\theta\in\Theta$. We assume that $\VV_\NN\subset L^p(\gamma;\HH)$, for some
$p\geq1$, where $L^p(\gamma;\HH)$ is understood in the sense of Bochner integration;
no further structural assumption is made on $\VV_\NN$.

As in \cite{ArampatzisKM:neuralmeasures}, we consider a random element
$\xi:\Omega\to\Xi$ with law $\gamma$, defined on a probability space
$\lr{\Omega,\FF,\p}$. Composing with $X_\theta$ yields the random element
$X_\theta\circ\xi$ of $\HH$, whose law is the push-forward
$\pushforward{X_\theta}{\gamma}$. We thus define the neural measure space
\begin{equation}\label{eq:VNstar}
  \VV_\NN^*=\lrr{\mu_\theta=\pushforward{X_\theta}{\gamma}\ \text{ for some neural
  operator } X_\theta\in\VV_\NN}\subset\PPP_p^\gamma(\HH),
\end{equation}
where, as in \cite{ArampatzisKM:neuralmeasures},
$\PPP_p^\gamma(\HH)=\lrr{\pushforward{X}{\gamma}:\ X\in L^p(\gamma;\HH)}$ is the
collection of laws of $p$-integrable maps. In the terminology of
\cite[Section 3.4]{Makridakis_notes:2026} this is a \emph{static} neural measure
space: its elements are generated from a fixed, known reference measure through a
parametrised map, and samples are produced by sampling $\gamma$ and applying
$X_\theta$. In contrast to the typical generative models, where the reference measure
is a standard Gaussian on some $\R^m$, here $\gamma$ is a measure on a space of
functions. In the application of \Cref{Se:2,Se:4}, $\gamma$ is the law of the
random parameter of a differential equation, but this is not required in the
definition.

On $\PPP_p^\gamma(\HH)$ we use the Wasserstein distance $W_p$,
\cite{AGS:2005, Villani_OT_book_2009}, and, for $X,Y\in L^p(\gamma;\HH)$, the
notation
\begin{equation}\label{distance:p:g}
  d_{p,\gamma}(X,Y)^p\coloneqq\int_\Xi\norm{X(\xi)-Y(\xi)}{\HH}^p\,\gamma(\ud\xi).
\end{equation}
Since the joint law $\pushforward{(X,Y)}{\gamma}$ is a plan between
$\pushforward{X}{\gamma}$ and $\pushforward{Y}{\gamma}$, we have,
%
\begin{equation}\label{eq:W:le:d}
  W_p\big(\pushforward{X}{\gamma},\pushforward{Y}{\gamma}\big)\le d_{p,\gamma}(X,Y).
\end{equation}
Notice that $d_{p,\gamma}(X,Y)$ depends on the maps $X$ and $Y$, and not only on
their laws.

\begin{example}[Gaussian reference measures]\label{ex:gaussian:prior}
A standard choice of reference measure is a centred Gaussian measure $\gamma=N(0,\Cov)$ on a separable
Hilbert space $\Xi$, with $\Cov$ a trace-class, self-adjoint, positive operator with
eigenpairs $(\lambda_k,\phi_k)_{k\ge1}$. Samples are then given by the
Karhunen--Lo\`eve expansion
\begin{equation}\label{eq:KL}
  \xi=\sum_{k\ge1}\sqrt{\lambda_k}\,z_k\,\phi_k,\qquad z_k\ \text{i.i.d.}\ N(0,1),
\end{equation}
see \cite[Section 2]{Dashti_Stuart2017}. Typical examples are Mat\'ern-type covariances
$\Cov=\sigma_\xi^2(\tau^2 I-\Delta)^{-\alpha}$ with suitable boundary conditions, whose
samples have a regularity determined by $\alpha$, and, for coefficients that must be
positive, the log-normal model in which the coefficient is $e^{\xi}$. In computations
the expansion \cref{eq:KL} is truncated at some $K$, but all objects below are defined
on $\Xi$ itself, and the constructions below are designed so that their behaviour does not
deteriorate as $K\to\infty$.
\end{example}

\subsection{Neural operators and encoders}\label{sec:NO}

We now describe specific choices of the class $\VV_\NN$. In
\cite{ArampatzisKM:neuralmeasures} the neural model $X_\theta:\Xi\to\HH$ was
determined by a neural network $g_\theta$ with inputs in $\R^{d_{\text{in}}}$ (the
variables $x$, or $(x,t)$) and $\R^{d_{\text{ran}}}$ (the random parameter). When
$\Xi$ is a space of functions, $g_\theta$ must act on functions. Following
\cite{lu2021learning, Stuart_NOper_JMLR:24, kovachki_Stuart2024operatorl_review} and
\cite[Section 6]{LoulakisMakridakis:2026}, we call a \emph{neural operator} a Borel map
$\Xi\to\HH$ determined by a given architecture and a finite number of parameters
$\theta\in\Theta$. Most architectures in use are of the form
\begin{equation}\label{eq:NO:encoder}
  X_\theta(\xi)(x)=g_\theta\big(x;\Enc(\xi)\big),
\end{equation}
where $\Enc_m:\Xi\to\R^m$ is a fixed linear \emph{discretisation map}, which
assigns to the random field $m$ degrees of freedom; in the operator learning
literature such maps are called encoders. We shall require that the
discretisations are consistent, in the sense that $\Enc_m(\xi)$ determines $\xi$
in the limit $m\to\infty$; see \Cref{sec:density}.
%
Examples of encoders are
the values of $\xi$ at $m$ sensor points, its values on a computational grid, or the
first $m$ coefficients $\inner{\xi}{\phi_k}$ of the Karhunen--Lo\`eve expansion
\cref{eq:KL}. The last choice is continuous on $\Xi$ and does not depend on any grid;
the evaluation of $\xi$ at sensor points is not continuous on $L^2$-type spaces, which
matters if Lipschitz properties with respect to $\xi$ are needed
\cite[Section 6]{LoulakisMakridakis:2026}. Fourier neural operators \cite{li2020fourier,
Stuart_NOper_JMLR:24} act on the grid values of $\xi$ through spectral convolutions and
are evaluated at the grid points in $x$.

\subsection{Constructions}\label{sec:constructions}

With \cref{eq:NO:encoder}, the constructions of
\cite[Section 3]{ArampatzisKM:neuralmeasures} extend as follows; in each case the
neural measure space is given by \cref{eq:VNstar}, under the integrability conditions
of \cite[Remark 3.1]{ArampatzisKM:neuralmeasures}. Here $\HH$ is a space of functions
defined on a domain $D\subset\R^{d_{\text{in}}}$.

\emph{Fully operator-based neural measures.} The neural model is
\cref{eq:NO:encoder}, with $g_\theta$ a neural network on
$\R^{d_{\text{in}}}\times\R^m$. This is precisely the fully network-based construction of
\cite[Section 3.1]{ArampatzisKM:neuralmeasures}, with the finite-dimensional random
parameter replaced by the encoding $\Enc(\xi)$. In particular, when $\Enc$ returns
Karhunen--Lo\`eve coefficients, the neural measure is that of
\cite{ArampatzisKM:neuralmeasures} for the truncated reference measure, and the only change is in
the interpretation: the truncation level $m$ is a discretisation parameter that should
be refined. The derivatives in $x$ that enter the residual are computed by automatic
differentiation, as in \cite{ArampatzisKM:neuralmeasures}.

\emph{Galerkin-type neural measures.} The Galerkin-NN
construction can be defined as follows. Using the fixed basis \(\{\psi_n\}_{n=1}^M\) of the finite-dimensional subspace \(\mathcal H_h\subset\mathcal H\), together with the network \(b_\theta:\mathbb R^m\to\mathbb R^M\), \eqref{eq:NO:encoder} can be represented as%
\begin{equation}\label{eq:galerkin:NO}
  X_\theta(\xi)=\sum_{n=1}^M b_\theta^{(n)}\big(\Enc(\xi)\big)\,\psi_n \, .
\end{equation}
%
with a fixed basis $\{\psi_n\}_{n=1}^M$ of a finite-dimensional subspace
$\HH_h\subset\HH$ and a network $b_\theta:\R^m\to\R^M$. For linear elliptic problems the construction \cref{eq:galerkin:NO} has the
advantage that the residual can be computed in a weak form, for instance in a
discrete dual norm, by standard finite element quadrature; cf.\ \Cref{rem:norms}.
With such a residual the stability constant in the error bounds of \Cref{Se:4}
is explicit (\Cref{rem:galerkin:stability}). For other problems, this construction can still benefit from advanced finite
element discretisations, while the dependence on the random parameter is represented by neural
networks.
The elements  $\{\psi_n\}$ can be also replaced by
a reduced basis, as in \cite{QiuDahmenChen:2025}.

\begin{remark}
[Polynomial chaos] The PCE-NN construction of
\cite[Section 3.2]{ArampatzisKM:neuralmeasures} extends formally, with $\{\phi_n\}$ a
Wiener--Hermite polynomial chaos basis of $L^2(\gamma)$ for Gaussian $\gamma$. The
number of basis functions grows combinatorially with the number of Karhunen--Lo\`eve
modes, and we do not pursue this construction here.
\end{remark}

\begin{remark}[Deep operator networks]\label{rem:deeponet}
Deep operator networks \cite{lu2021learning} have the form \cref{eq:galerkin:NO}
with the fixed basis replaced by the output of a second network,
$\psi_n=t_\theta^{(n)}$ with $t_\theta:\R^{d_{\text{in}}}\to\R^M$; $b_\theta$ and
$t_\theta$ are then called the branch and the trunk network. The two constructions differ both in theory and in computation. In
\cref{eq:galerkin:NO} the model takes values in the fixed space $\HH_h$, and in
certain cases the properties of the discretisation in this space can be used to
derive stability estimates. In addition, \cref{eq:galerkin:NO} gives access to
Galerkin-type discretisations of the underlying differential equation, in place
of neural network solvers, while retaining the flexibility of neural measures in
the representation of the uncertainty.\end{remark}

\subsection{Relation to function learning in infinite dimensions}\label{sec:NM:FL}

The inequality \cref{eq:W:le:d} provides the link between the approximation of
measures by elements of $\VV_\NN^*$ and the learning of functions defined on
infinite-dimensional spaces. 

In this section we consider $\nu\in\PPP_p^\gamma(\HH)$ be a target measure and
let $U\in L^p(\gamma;\HH)$ be such that $\nu=\pushforward{U}{\gamma}$. Then, for
every $X_\theta\in\VV_\NN$,
\begin{equation}\label{eq:NM:FL}
  W_p(\mu_\theta,\nu)\le d_{p,\gamma}(X_\theta,U)=\norm{X_\theta-U}{L^p(\gamma;\HH)},
\end{equation}
and the right-hand side is precisely the error of the operator learning problem
considered in \cite[Section 6]{LoulakisMakridakis:2026}, with input space $\Xi$,
input measure $\gamma$, output space $\HH$ and target map $U$. Thus neural operators
enter here simply as discrete spaces for function learning in infinite dimensions,
and results available for this problem have direct consequences for the neural
measure spaces.  We observe that in view of    \eqref{eq:NM:FL} the density of the neural measure space in the Wasserstein distance
follows from the density of the generating maps in $L^p(\gamma;\HH)$. Universal
approximation results of this type are available for specific architectures and
function spaces; see, e.g.,
\cite{Mishra:deeponets:2022, Stuart_NOper_JMLR:24}. In the next section we consider reference measures on separable Banach spaces, with emphasis on the Gaussian case. The 
result applies to any class of the form \cref{eq:NO:encoder} and reduces the
question to a finite-dimensional approximation property.

Regarding the function learning problem, a first observation  is   a Céa-type estimate for the minimiser.  
{If $X_{\theta^*}$ is a minimiser of
$d_{p,\gamma}(\cdot,U)$ over $\VV_\NN$, then
\begin{equation}\label{eq:cea}
  W_p(\mu_{\theta^*},\nu)\le\inf_{X\in\VV_\NN}\norm{X-U}{L^p(\gamma;\HH)} .
\end{equation}}

Furthermore we consider the learning problem through a sample, $\{ \xi _i (\omega) \},$ for fixed $\omega,$ i.e.  the minimisation problem
\begin{equation}\label{eq:FL:loss}
  \min_{X\in\VV_\NN}\ \frac1N\sum_{i=1}^N\norm{X(\xi_i(\omega))-U(\xi_i(\omega))}{\HH}^p\, .
\end{equation}
Here $\xi_1,\xi_2,\ldots$ are i.i.d.\ $\Xi$-valued random variables on
$\lr{\Omega,\FF,\p}$ with common law $\gamma.$  Let
$\gamma_{N,\omega}=\frac1N\sum_{i=1}^N\delta_{\xi_i(\omega)}$ be the corresponding
empirical measure, and assume that for each $\omega$ the problem \eqref{eq:FL:loss}
%
has a solution, denoted by $X_{N,\omega}\in\VV_\NN$, depending measurably on $\omega$.

\begin{proposition}[Estimates through function learning]\label{prop:function:learning}
Let $\mu_{N,\omega}=\pushforward{X_{N,\omega}}{\gamma}\in\VV_\NN^*$ and let
$\zeta_\omega\coloneqq\norm{X_{N,\omega}-U}{\HH}:\Xi\to\R$. Then, for each
$\omega\in\Omega$ and each $\varPhi\in\VV_\NN$,
\begin{equation}\label{eq:FL:est}
  W_p(\mu_{N,\omega},\nu)\le
  \Big\{\frac1N\sum_{i=1}^N\norm{\varPhi(\xi_i(\omega))-U(\xi_i(\omega))}{\HH}^p\Big\}^{1/p}
  +W_p\big(\pushforward{\zeta_\omega}{\gamma},\pushforward{\zeta_\omega}{\gamma_{N,\omega}}\big).
\end{equation}
\end{proposition}

\begin{proof}
By \cref{eq:NM:FL}, $W_p(\mu_{N,\omega},\nu)\le\norm{X_{N,\omega}-U}{L^p(\gamma;\HH)}$,
and the bound of the right-hand side is \cite[Theorem 6.1]{LoulakisMakridakis:2026}.
\end{proof}

\begin{remark}\label{rem:FL}
The Wasserstein term on the right-hand side of \cref{eq:FL:est} compares two measures
on the real line, whatever the spaces $\Xi$ and $\HH$ are, and no bound on the
parameters or on the size of the class $\VV_\NN$ is required, see
\cite{LoulakisMakridakis:2026} for a detailed discussion. The convergence results
of \cite[Section 6.4]{LoulakisMakridakis:2026}, including those for approximate local
minimisers with bounded losses, apply to the maps $X_{N,\omega}$ as well. 
\end{remark}

\begin{remark}[neural measure spaces and distances]\label{rem:generality}
The spaces $\VV_\NN^*$ are approximation spaces for $\PPP_p^\gamma(\HH)$ and can be
combined with different distances or divergences between probability measures,
leading to different algorithms, see \cite[Section 4]{ArampatzisKM:neuralmeasures} and
\cite[Section 3.4]{Makridakis_notes:2026}. The estimates \cref{eq:NM:FL,eq:cea}
correspond to the case where the model and the target are compared through their
representations $X_\theta$ and $U$ with respect to the same reference measure; this
is the case considered in the present paper, and it is the simplest to implement.
Distances which depend only on the laws $\mu_\theta$ and $\nu$ lead to methods in
which the neural operator is not required to approximate a specific map. The
development of such methods is beyond the scope of this work.
\end{remark}

\subsection{Expressiveness: density in the Wasserstein space}\label{sec:density}

An appropriate notion of approximability for a neural measure space is that every
measure of the target class can be approximated by elements of the space,
\cite{Makridakis_notes:2026}. We verify this for Gaussian reference measures on
separable Banach spaces, building on the finite-dimensional universal
approximation results of \cite[Appendix A]{ArampatzisKM:neuralmeasures}.

Let $\Xi$ be a separable Banach space and $\gamma=N(0,\Cov)$ a centred Gaussian
measure on $\Xi$, with covariance operator $\Cov:\Xi^*\to\Xi$ and Cameron--Martin
space $\mathcal E_\gamma$. We denote by $\Xi^*_\gamma$ the closure of $\Xi^*$ in
$L^2(\gamma)$; its elements are centred Gaussian random variables, and $\Cov$
extends uniquely to an isometric isomorphism $\Xi^*_\gamma\to\mathcal E_\gamma$,
still denoted by $\Cov$, see \cite[Lemma 2.4.1]{bogachev1998gaussian}. Since
	$\mathcal E_\gamma$ is separable and $\mathcal{C}(\Xi^*)$ is a dense linear subspace of it, there exists an orthonormal basis $\{\phi_k\}_{k\ge 1}\subset \mathcal{C}(\Xi^*)$ of $\mathcal E_\gamma$. Set $\widehat{\phi}_k :=\mathcal{C}^{-1}\phi_k \in \Xi^*$, $k\ge 1$.  Then
$(\widehat\phi_k)_{k\ge1}$ is an orthonormal basis of $\Xi^*_\gamma$ and, being
orthonormal and jointly Gaussian, the $\widehat\phi_k$ are independent $N(0,1)$
random variables under $\gamma$. For $m\in\N$ we consider the discretisation maps
\begin{equation}\label{eq:KL:encoder}
  \Enc_m(\xi)\coloneqq\big(\widehat\phi_1(\xi),\dots,\widehat\phi_m(\xi)\big)\in\R^m,
  \qquad\text{so that}\qquad \pushforward{\Enc_m}{\gamma}=N(0,I_m)\eqqcolon\gamma_m ,
\end{equation}
which are linear and continuous on $\Xi$. If $\Xi$ is a Hilbert space and
$(\lambda_k,e_k)_{k\ge1}$ are the eigenpairs of $\Cov$, one may take
$\phi_k=\sqrt{\lambda_k}\,e_k$ and
$\widehat\phi_k=\lambda_k^{-1/2}\inner{\cdot}{e_k}_\Xi$, and $\Enc_m$ returns the
first $m$ coefficients of the Karhunen--Lo\`eve expansion \cref{eq:KL}; other
choices are discussed in \Cref{rem:Em:computable}.

Let $\NN_{m}$ denote a class of neural networks
$g:\R^{d_{\text{in}}}\times\R^m\to\R^{d_{\text{out}}}$, see \cite[Definition 2.2]{neufeld2025universalapproximationresultsneural} or \cite[Appendix A]{ArampatzisKM:neuralmeasures} for an example of such a class, and consider the fully
operator-based neural measures
\begin{equation*}
  \hat\VV^*\coloneqq\bigcup_{m\in\N}\lrr{\pushforward{X}{\gamma}:\
  X(\xi)=g\big(\cdot;\Enc_m(\xi)\big),\ g\in\NN_m,\ X\in L^2(\gamma;\HH)}.
\end{equation*}

\begin{theorem}[density in the Wasserstein space]\label{thm:density}
Assume that for every $m\in\N$ the set of maps
\begin{equation*}
  \lrr{\varrho\mapsto g(\cdot;\varrho):\ g\in\NN_m}
\end{equation*}
is dense in $L^2(\gamma_m;\HH)$. Then $\hat\VV^*$ is dense in
$\big(\PPP_2^\gamma(\HH),W_2\big)$.
\end{theorem}

\begin{proof}

Let $\nu=\pushforward{q}{\gamma}\in\PPP_2^\gamma(\HH)$ with $q\in L^2(\gamma;\HH)$,
and $\varepsilon>0$. Let $\FF_m\coloneqq\sigma(\Enc_m)$ and
$\FF_\infty\coloneqq\sigma\big(\bigcup_{m}\FF_m\big)\subset\Bor{\Xi}$. We first
show that $\FF_\infty$ and $\Bor{\Xi}$ have the same completion with respect to
$\gamma$. For every $\ell\in\Xi^*$,
\begin{equation*}
  \ell=\sum_{k\ge1}\inner{\Cov\ell}{\phi_k}_{\mathcal E_\gamma}\,\widehat\phi_k
  \qquad\text{in } L^2(\gamma),
\end{equation*}
because $\inner{\ell}{\widehat\phi_k}_{L^2(\gamma)}
=\inner{\Cov\ell}{\phi_k}_{\mathcal E_\gamma}$. A subsequence of the partial sums
converges $\gamma$-almost everywhere, hence $\ell$ is measurable with respect to
the completion of $\FF_\infty$. Since $\Xi$ is separable,
$\Bor{\Xi}=\sigma(\Xi^*)$, \cite[Theorem A.3.7]{bogachev1998gaussian}, and the
claim follows. Consequently $\E[q\,|\,\FF_\infty]=q$ $\gamma$-almost everywhere,
and by the martingale convergence theorem in Bochner spaces 
\cite[Chapter 3]{tuomas3analysis},
$q_m\coloneqq\E[q\,|\,\FF_m]\to q$ in $L^2(\gamma;\HH)$; choose $m$ with
$\norm{q-q_m}{L^2(\gamma;\HH)}<\varepsilon/2$. By the Doob--Dynkin lemma,
$q_m=h_m\circ\Enc_m$ for a Borel map $h_m:\R^m\to\HH$, and by \cref{eq:KL:encoder}
$\norm{h_m}{L^2(\gamma_m;\HH)}=\norm{q_m}{L^2(\gamma;\HH)}<\infty$. By assumption there is
$g\in\NN_m$ with $\norm{h_m-g}{L^2(\gamma_m;\HH)}<\varepsilon/2$, and, again by
\cref{eq:KL:encoder}, $X\coloneqq g(\cdot;\Enc_m(\cdot))$ satisfies
$\norm{q_m-X}{L^2(\gamma;\HH)}=\norm{h_m-g}{L^2(\gamma_m;\HH)}$. Hence
$X\in L^2(\gamma;\HH)$, $\pushforward{X}{\gamma}\in\hat\VV^*$ and
\begin{equation*}
  W_2\big(\nu,\pushforward{X}{\gamma}\big)\le d_{2,\gamma}(q,X)
  \le\norm{q-q_m}{L^2(\gamma;\HH)}+\norm{q_m-X}{L^2(\gamma;\HH)}<\varepsilon. 
  \end{equation*}\qedhere

\end{proof}

\begin{remark}[computation of $\Enc_m$]\label{rem:Em:computable}
In the algorithms of \Cref{Se:5} the map $\Enc_m$ is not applied to a given
field: the coefficients $z\sim N(0,I_m)$ are sampled, and the field is
synthesised as $\xi=\sum_{k\le m}z_k\phi_k$, so that $\Enc_m(\xi)=z$; see
\Cref{sec:pcn:discrete}. What is required is therefore the basis
$(\phi_k)$. When $\Enc_m$ has to be evaluated at a given $\xi$, this is possible
for the following choices. (i) If $\Xi$ is a Hilbert space and
$(\lambda_k,e_k)$ are the eigenpairs of $\mathcal C$, then
$\phi_k=\sqrt{\lambda_k}\,e_k$ and
$\widehat\phi_k(\xi)=\lambda_k^{-1/2}\inner{\xi}{e_k}_\Xi$. (ii) Let
$\ell_1,\dots,\ell_m\in\Xi^*$ be linearly independent in $L^2(\gamma)$, e.g.,
point evaluations at $x_1,\dots,x_m$ when the elements of $\Xi$ are continuous
functions. Their covariance matrix $G_{ij}=\ell_i(\mathcal C\ell_j)$, which for
point evaluations is the kernel matrix $c(x_i,x_j)$, is positive definite, and
with $G=LL^{\top}$ its Cholesky factorisation, the Gram--Schmidt procedure gives
\begin{equation*}
  \Enc_m(\xi)=L^{-1}\big(\ell_1(\xi),\dots,\ell_m(\xi)\big),\qquad
  \phi_k=\sum_{j=1}^m (L^{-1})_{kj}\,\mathcal C\ell_j .
\end{equation*}
Thus $\Enc_m$ consists of the values of the functionals $\ell_j$, normalised so
that $\pushforward{\Enc_m}{\gamma}=N(0,I_m)$, and only the covariance and an
$m\times m$ factorisation are needed. \Cref{thm:density} applies provided the
functionals $(\ell_j)_{j\ge1}$ span a dense subspace of
$\overline{\Xi^*}^{\,L^2(\gamma)}$.
\end{remark}

\begin{remark}\label{rem:density}
(a) The hypothesis of \Cref{thm:density} is the finite-dimensional universal
approximation property for the Gaussian reference measure $\gamma_m$, which is
established  for $\HH$ a Sobolev space,
under conditions on the activation function and on the reference measure of
\cite[Theorem 2.7]{neufeld2025universalapproximationresultsneural}, see also   \cite[Appendix A]{ArampatzisKM:neuralmeasures}.
(b) The same argument applies to the Galerkin construction \cref{eq:galerkin:NO} with
the Karhunen--Lo\`eve encoder, giving density in $\PPP_2^\gamma(\HH_h)$ whenever the
coefficient networks are dense in $L^2(\gamma_m)$, as in the Galerkin case of
\cite[Appendix A]{ArampatzisKM:neuralmeasures}; density in $\PPP_2^\gamma(\HH)$ then
follows as $\HH_h$ is refined.
(c) Other encoders and architectures can be treated through the universal
approximation results for neural operators in $L^2$ with respect to a measure on the
input space \cite{Stuart_NOper_JMLR:24, Mishra:deeponets:2022}, combined with
$W_2\le d_{2,\gamma}$.
(d) Notice that in the proof any $q$ with $\pushforward{q}{\gamma}=\nu$ can be used;
compare to  \Cref{rem:generality}.
\end{remark}


\section{Bayesian inverse problems with random-field parameters}\label{Se:2}

\subsection{The forward problem and the prior}\label{sec:Prob}

We consider, as in \cite[Section 2]{ArampatzisKM:neuralmeasures}, the forward
problem
\begin{equation}\label{eq:RPDE}
\begin{split}
&A_\xi u(x;\xi)=f(x;\xi) \quad \forall\, x\in D,\\
&B_\xi u(x;\xi)=g(x;\xi) \quad \forall\, x\in \Gamma_D,
\end{split}
\end{equation}
where $D$ is a bounded domain (possibly a space--time cylinder), $\Gamma_D$ is the part
of its boundary where boundary or initial conditions are imposed,
$A_\xi:\HH\to\tilde\HH$ is a $\xi$-parametrised differential operator and
$B_\xi:\HH\to\overline\HH$ the associated boundary operator. Here $\HH$,
$\tilde\HH$ and $\overline\HH$ are separable Hilbert spaces. In contrast to
\cite{ArampatzisKM:neuralmeasures}, the parameter $\xi$ now takes values in a separable
Banach space $\Xi$ of functions on $D$, for instance a space of coefficients, sources
or forcing terms, and is distributed according to a Borel probability measure $\gamma$
on $\Xi$, the \emph{prior}.

For a measurable map $q:\Xi\to\HH$ we write, as in \cite{ArampatzisKM:neuralmeasures},
\begin{equation*}
  \mathcal{A}q(\xi)\coloneqq A_\xi q(\xi),\qquad \mathcal{B}q(\xi)\coloneqq B_\xi q(\xi),
  \qquad \xi\in\Xi .
\end{equation*}

\begin{assumption}[well-posedness of the forward problem]\label{ass:wellposed}
For $\gamma$-almost every $\xi\in\Xi$ the operators $A_\xi$ and $B_\xi$ are well
defined and \cref{eq:RPDE} has a unique solution $u(\cdot;\xi)\in\HH$. The solution map
$U:\Xi\to\HH$, $U(\xi)\coloneqq u(\cdot;\xi)$, is Borel measurable and
$U\in L^2(\gamma;\HH)$. Moreover, there is a class $S\subset L^2(\gamma;\HH)$,
containing $U$ and the neural models of \Cref{Se:3}, such that for every $q\in S$
\begin{equation}\label{hypothesis:3}
  \mathcal{A}q\in L^2(\gamma;\tilde\HH)\quad\text{and}\quad \mathcal{B}q\in L^2(\gamma;\overline\HH).
\end{equation}
\end{assumption}

The law of the solution is
$\nu_u\coloneqq\pushforward{U}{\gamma}\in\PPP_2^\gamma(\HH)$. In the setting of
\Cref{Se:3}, the prior $\gamma$ is the reference measure, $U$ is the target map and
$\nu_u$ the target measure; for Gaussian priors see \Cref{ex:gaussian:prior}.

\subsection{Observations and Bayes' theorem}

The solution is observed through a bounded linear operator
$\Obs:\HH\to\R^J$ with additive Gaussian noise,
\begin{equation}\label{eq:obs}
  y=\PtO(\xi)+\eta,\qquad \PtO\coloneqq\Obs\circ U:\Xi\to\R^J,\qquad
  \eta\sim N(0,\Gamma),
\end{equation}
where $\Gamma\in\R^{J\times J}$ is symmetric positive definite and $\eta$ is
independent of $\xi$. We write $\nG{v}\coloneqq\abs{\Gamma^{-1/2}v}$ for $v\in\R^J$.

\begin{assumption}[observations]\label{ass:obs}
$\Obs:\HH\to\R^J$ is linear and bounded, with norm $\norm{\Obs}{}$.
\end{assumption}

\Cref{ass:obs} holds for local averages
$\Obs_j(u)=\int_D u\,\kappa_j\,\ud x$ with $\kappa_j\in L^2(D)$ whenever $\HH$ embeds
continuously in $L^2(D)$, and for point evaluations $\Obs_j(u)=u(x_j)$ whenever $\HH$
embeds continuously in $C(\overline D)$, for example $\HH=H^2(D)$ in dimension
$d\le3$. The choice of $\HH$ is therefore tied to the choice of norms in the training
loss; see \Cref{rem:norms}.

Define the potential (negative log-likelihood)
\begin{equation}\label{eq:potential}
  \Phi(\xi;y)\coloneqq\frac12\nG{y-\PtO(\xi)}^2
  =\hat\Phi\big(U(\xi);y\big),\qquad
  \hat\Phi(u;y)\coloneqq\frac12\nG{y-\Obs u}^2,\quad u\in\HH .
\end{equation}

\begin{proposition}[Bayes' theorem]\label{prop:bayes}
Under \Cref{ass:wellposed,ass:obs}, for every $y\in\R^J$ the measure $\gamma^y$ defined by
\begin{equation}\label{eq:posterior}
  \frac{\ud\gamma^y}{\ud\gamma}(\xi)=\frac{1}{Z(y)}\,e^{-\Phi(\xi;y)},\qquad
  Z(y)\coloneqq\int_\Xi e^{-\Phi(\xi;y)}\,\gamma(\ud\xi),
\end{equation}
is a well-defined probability measure on $\Xi$, the posterior, and
$0<Z(y)\le1$.
\end{proposition}

\begin{proof}
$\Phi(\cdot;y)$ is measurable, being the composition of the measurable map $U$ with
the continuous map $u\mapsto\hat\Phi(u;y)$, and takes values in $[0,\infty)$. Hence
$e^{-\Phi}\in(0,1]$ everywhere, and $Z(y)\in(0,1]$ since $\gamma$ is a probability
measure. That $\gamma^y$ is the conditional law of $\xi$ given $y$ under
\cref{eq:obs} is the infinite-dimensional Bayes' theorem, see
\cite[Section 3]{Dashti_Stuart2017}.
\end{proof}


\subsection{Parameter and state posteriors}

The posterior $\gamma^y$ is a measure on the parameter space $\Xi$. Many quantities
of interest, however, depend on the parameter only through the solution, that is,
they are of the form $h\circ U$ with $h:\HH\to\R$. For these, the relevant object is
the \emph{state posterior}
\begin{equation}\label{eq:state:posterior}
  \nu^y\coloneqq\pushforward{U}{\gamma^y}\in\PPP(\HH),
\end{equation}
which has an explicit density with respect to the prior law of the solution
$\nu_u=\pushforward{U}{\gamma}$.

\begin{lemma}[state posterior]\label{lem:state:posterior}
Under \Cref{ass:wellposed,ass:obs},
\begin{equation}\label{eq:state:density}
  \frac{\ud\nu^y}{\ud\nu_u}(u)=\frac{1}{Z(y)}\,e^{-\hat\Phi(u;y)},\qquad
  Z(y)=\int_\HH e^{-\hat\Phi(u;y)}\,\nu_u(\ud u).
\end{equation}
\end{lemma}

\begin{proof}
For bounded measurable $h:\HH\to\R$, by \cref{eq:potential,eq:posterior} and the
definition of the push-forward,
\begin{equation*}
\begin{split}
  \int_\HH h\,\ud\nu^y=\int_\Xi h\big(U(\xi)\big)\,\gamma^y(\ud\xi)
  &=\frac{1}{Z(y)}\int_\Xi h\big(U(\xi)\big)e^{-\hat\Phi(U(\xi);y)}\,\gamma(\ud\xi)\\
  &=\frac{1}{Z(y)}\int_\HH h(u)\,e^{-\hat\Phi(u;y)}\,\nu_u(\ud u).
\end{split}
\end{equation*}
Taking $h\equiv1$ gives the expression for $Z(y)$.
\end{proof}

\begin{remark}[which posterior is needed]\label{rem:which:posterior}
\Cref{lem:state:posterior} rests on the fact that the likelihood depends on $\xi$ only
through $U(\xi)$. Expectations under $\nu^y$ are expectations under $\gamma^y$ of
functions that are measurable with respect to the $\sigma$-algebra generated by $U$.
This has a practical consequence: to approximate $\nu^y$ it suffices to approximate
the \emph{measure} $\nu_u$, while to approximate $\gamma^y$, for instance to recover the
unknown coefficient itself, one needs an approximation of the of the observed part of the \emph{map} $U$. Neural
measures of the form $\pushforward{X_\theta}{\gamma}$ provide both; generator-based
neural measures \cite[Section 4.2]{ArampatzisKM:neuralmeasures}, whose latent variable
is not the parameter, provide only the first. \Cref{thm:measure:level} and
\Cref{thm:error:transfer} treat the two cases.
\end{remark}


\section{A surrogate for the likelihood based on neural measures}\label{Se:4}

We now use the neural measure spaces of \Cref{Se:3}, with the prior $\gamma$ as
reference measure, within the Bayesian framework of \Cref{Se:2}. The neural
measure can be trained as in \cite{ArampatzisKM:neuralmeasures}, using
residual-based losses. This is one possible choice: depending on the form of the
forward problem, other loss functionals may be used; see \Cref{Se:6}, where the
Dirichlet energy is used for the Darcy flow. The trained model provides a
surrogate for the likelihood, and thus surrogate posteriors, whose error we
estimate. The estimates are derived for the residual-based loss; they can be
extended to other loss functionals and other equations with appropriate
modifications.

\subsection{Training}\label{sec:training}

For a neural model $X_\theta\in S$ define the residual
\begin{equation}\label{eq:residual}
  r_\theta(\xi)\coloneqq\Big(\norm{A_\xi X_\theta(\xi)-f(\cdot;\xi)}{\tilde\HH}^2
  +\norm{B_\xi X_\theta(\xi)-g(\cdot;\xi)}{\overline\HH}^2\Big)^{1/2},
  \qquad \xi\in\Xi,
\end{equation}
and the loss
\begin{equation}\label{eq:loss}
  \Loss(\theta)\coloneqq\norm{r_\theta}{L^2(\gamma)}^2
  =\norm{\mathcal{A}X_\theta-\mathcal{A}U}{L^2(\gamma;\tilde\HH)}^2
  +\norm{\mathcal{B}X_\theta-\mathcal{B}U}{L^2(\gamma;\overline\HH)}^2 .
\end{equation}
By \cite[Section 4.1]{ArampatzisKM:neuralmeasures}, $\Loss(\theta)$ is the sum of the
squared Wasserstein distances $W_2(\tilde A\odot\mu_\theta,\delta_0)^2+
W_2(\tilde B\odot\mu_\theta,\delta_0)^2$ of the transformed residual laws from the
Dirac mass at the origin, and it involves only the data $f,g$ and the model; no
solution of \cref{eq:RPDE} is required. In practice $\Loss$ is replaced by the
Monte Carlo estimate
\begin{equation}\label{eq:loss:empirical}
  \Loss_M(\theta)\coloneqq\frac1M\sum_{\ell=1}^M r_\theta(\xi_\ell)^2,
  \qquad \xi_\ell\ \text{i.i.d.}\ \sim\gamma,
\end{equation}
in which the norms in \cref{eq:residual} are in turn approximated by quadrature or by
sampling in $D$ and $\Gamma_D$, as in \cite[Section 5]{ArampatzisKM:neuralmeasures}.

\begin{remark}[choice of norms]\label{rem:norms}
The norms of
$\tilde\HH$ and $\overline\HH$ in \cref{eq:residual} are often chosen as $L^2$ norms for
computational convenience. For the error bounds of \Cref{Se:4}, these norms must be
chosen so that the residual controls the error in $\HH$
(\Cref{ass:stability}), and $\HH$ must be strong enough for the observations
(\Cref{ass:obs}). For second-order elliptic problems with smooth coefficients on
convex domains, imposing the boundary conditions exactly through the architecture
and using the $L^2(D)$ norm of the interior residual gives control in $H^2(D)$ by
elliptic regularity, which allows point observations in dimension $d\le3$; using the
$H^{-1}(D)$ norm of the residual, computed in weak form with
\cref{eq:galerkin:NO}, gives control only in $H^1(D)$, which allows local averages.
See \cite{GGM_pinn_IMA:2025} for a systematic discussion of stability for
physics-informed losses.
\end{remark}


\subsection{Surrogate posteriors}

Let $X_\theta$ be a trained neural model and $\mu_\theta=\pushforward{X_\theta}{\gamma}$.
The surrogate parameter-to-observable map and potential are
\begin{equation}\label{eq:surrogate:potential}
  \PtO_\theta\coloneqq\Obs\circ X_\theta,\qquad
  \Phi_\theta(\xi;y)\coloneqq\frac12\nG{y-\PtO_\theta(\xi)}^2
  =\hat\Phi\big(X_\theta(\xi);y\big),
\end{equation}
and the 
  surrogate posteriors and state posteriors are
\begin{equation}\label{eq:surrogate:posteriors}
  \frac{\ud\gamma^y_\theta}{\ud\gamma}(\xi)=\frac{e^{-\Phi_\theta(\xi;y)}}{Z_\theta(y)},
  \qquad
  \nu^y_\theta\coloneqq\pushforward{X_\theta}{\gamma^y_\theta},
  \qquad
  Z_\theta(y)\coloneqq\int_\Xi e^{-\Phi_\theta(\xi;y)}\,\gamma(\ud\xi)\in(0,1].
\end{equation}
Exactly as in \Cref{lem:state:posterior},
\begin{equation}\label{eq:surrogate:state:density}
  \frac{\ud\nu^y_\theta}{\ud\mu_\theta}(u)=\frac{1}{Z_\theta(y)}\,e^{-\hat\Phi(u;y)},
\end{equation}
so $\nu^y_\theta$ depends on $X_\theta$ only through the neural measure $\mu_\theta$.
For a general neural measure $\mu\in\PPP(\HH)$, not necessarily a push-forward of
$\gamma$, we \emph{define} the surrogate state posterior $\nu^y_\mu$ by
\cref{eq:surrogate:state:density} with $\mu_\theta$ replaced by $\mu$.

\subsection{An estimate involving only the neural measure}\label{sec:measure:level}

Throughout this section we write
\begin{equation}\label{eq:L:ell}
  L(u)\coloneqq e^{-\hat\Phi(u;y)},\quad u\in\HH,\qquad
  \ell\coloneqq e^{-1/2}\,\norm{\Gamma^{-1/2}}{}\,\norm{\Obs}{},
\end{equation}
where $\norm{\Gamma^{-1/2}}{}$ is the spectral norm, so that $e^{-\Phi}=L\circ U$ and
$e^{-\Phi_\theta}=L\circ X_\theta$. The likelihood $L$, viewed as a function on the
solution space, is bounded and Lipschitz.

\begin{lemma}\label{lem:lip}
Under \Cref{ass:obs}, $0<L\le1$ and, for all $u,v\in\HH$,
\begin{equation}\label{eq:pf:lip}
  \abs{L(u)-L(v)}\le\ell\,\norm{u-v}{\HH},\qquad
  \abs{L(u)^{1/2}-L(v)^{1/2}}\le\tfrac{1}{\sqrt2}\,\ell\,\norm{u-v}{\HH}.
\end{equation}
Moreover, $\bigl| e^{-\Phi(\xi)} - e^{-\Phi_\theta(\xi)} \bigr| \le e^{-1/2} \|\Gamma^{-1/2}\| \, |\mathcal{G}(\xi) - \mathcal{G}_\theta(\xi)|$ for all $\xi \in \Xi$.
\end{lemma}

\begin{proof}
For $\rho(s)=e^{-s^2/2}$ and $\sigma(s)=e^{-s^2/4}$, $s\ge0$, we have
$\sup|\rho'|=e^{-1/2}$ and $\sup|\sigma'|=e^{-1/2}/\sqrt2$. Moreover
$L(u)=\rho(\nG{y-\Obs u})$, $L(u)^{1/2}=\sigma(\nG{y-\Obs u})$ and
\begin{equation*}
  \abs{\nG{y-\Obs u}-\nG{y-\Obs v}}\le\norm{\Gamma^{-1/2}}{}\norm{\Obs}{}\norm{u-v}{\HH}.
\end{equation*}
The last assertion follows in the same way, with $\PtO(\xi)$ and $\PtO_\theta(\xi)$ in place
of $\Obs u$ and $\Obs v$.
\end{proof}

The first error bound compares the true state posterior $\nu^y$ with the surrogate
state posterior generated by an arbitrary neural measure, through a distance between
the prior laws only.

\begin{theorem}[state posterior from a neural measure]\label{thm:measure:level}
Let \Cref{ass:wellposed,ass:obs} hold and $y\in\R^J$. For every $\mu\in\PPP_1(\HH)$ and
every bounded Lipschitz $h:\HH\to\R$,
\begin{equation}\label{eq:thm:iv}
  \abs{\nu^y(h)-\nu^y_\mu(h)}\le\frac{2\ell\norm{h}{\infty}+\Lip(h)}{Z(y)}\,W_1(\nu_u,\mu).
\end{equation}
\end{theorem}

\begin{proof}
Let $Z_\mu=\int L\,\ud\mu>0$. By \cref{eq:state:density} and the definition of
$\nu^y_\mu$,
\begin{equation*}
  \nu^y(h)-\nu^y_\mu(h)=\frac{1}{Z}\Big(\int hL\,\ud\nu_u-\int hL\,\ud\mu\Big)
  +\frac{Z_\mu-Z}{Z}\,\nu^y_\mu(h).
\end{equation*}
By \Cref{lem:lip}, $hL$ is Lipschitz with constant at most $\norm{h}{\infty}\ell+\Lip(h)$
and $L$ is Lipschitz with constant $\ell$; moreover $\abs{\nu^y_\mu(h)}\le\norm{h}{\infty}$.
The Kantorovich--Rubinstein duality \cite{Villani_OT_book_2009} bounds the two
differences of integrals by the corresponding Lipschitz constants times
$W_1(\nu_u,\mu)$, which gives \cref{eq:thm:iv}.
\end{proof}

\begin{remark}[estimates on measures and estimates on maps]\label{rem:measure:vs:map}
For a neural measure $\mu_\theta=\pushforward{X_\theta}{\gamma}\in\VV_\NN^*$, by
\cref{eq:W:le:d},
\begin{equation*}
  W_1(\nu_u,\mu_\theta)
  \le d_{1,\gamma}(U,X_\theta),
\end{equation*}
and thus \cref{eq:thm:iv} is implied by the control of the underlying map, which is
discussed next. Notice, however, that \Cref{thm:measure:level} does not require such
control: it holds for any $\mu\in\PPP_1(\HH)$, whatever the mechanism which generated
it. With the residual-based training adopted in this paper the neural model
$X_\theta$ is driven towards the solution map $U$, and one does not expect a
substantial gain from \cref{eq:thm:iv} over the estimates of
\Cref{thm:error:transfer}. The estimate becomes relevant when the neural measure
spaces are combined with losses defined on laws, see \Cref{rem:generality}. Its
limitation is that it concerns only quantities of interest which depend on the
parameter through the solution, see \Cref{rem:which:posterior}.
\end{remark}

\subsection{Estimates in terms of the training loss}\label{sec:map:level}

For the  posterior the map underlying the neural measure matters, and the
error bounds require that the residual controls the error of the map.

\begin{assumption}[stability]\label{ass:stability}
There is a function $\kappa \in L^2(\gamma)$, $\kappa \ge 0$, such that, for $\gamma$-almost every $\xi \in \Xi$ and every $q \in S$,
	$$
	\|q(\xi) - U(\xi)\|_{\mathcal{H}}
	\le \kappa(\xi) \Bigl( \|A_\xi q(\xi) - f(\cdot;\xi)\|_{\hat{\mathcal{H}}}
	+ \|B_\xi q(\xi) - g(\cdot;\xi)\|_{\overline{\mathcal{H}}} \Bigr).
	$$
\end{assumption}

For linear problems, \Cref{ass:stability} is a  bound on the inverse of
$(A_\xi,B_\xi)$ between the residual spaces and $\HH$.

We denote by $\dH$ the Hellinger distance,
$\dH(\mu_1,\mu_2)^2=\frac12\int\big(\sqrt{\ud\mu_1/\ud\lambda}-
\sqrt{\ud\mu_2/\ud\lambda}\big)^2\ud\lambda$ for any $\lambda$ dominating $\mu_1,\mu_2$.

\begin{theorem}[error of the surrogate posteriors]\label{thm:error:transfer}
Let \Cref{ass:wellposed,ass:obs} hold,  let $X_\theta \in S$ and $y \in \R^J$.
	\begin{enumerate}
		
		\item[(i)] The  posterior satisfies
		\begin{align*}
			d_{\rm{H}}(\gamma^y, \gamma_\theta^y)
			\le \frac{\sqrt{2}e^{-1/2}\, \|\Gamma^{-1/2}\|}{Z(y)^{1/2}}\,
			\|\mathcal{G} - \mathcal{G}_\theta\|_{L^1(\gamma;\R^J)}
			\le \frac{\sqrt{2}\,\ell}{Z(y)^{1/2}}\, d_{1,\gamma}(U, X_\theta).
		\end{align*}
		
		\item[(ii)] The state posterior, for every Lipschitz
		$h \colon \mathcal{H} \to \R$, satisfies
		\begin{align*}
			|\nu^y(h) - \nu_\theta^y(h)|
			&\le  \frac{ 2\ell \|h\|_{\infty}+{\rm Lip}(h)}{Z(y)} W_1(\nu_u,\mu_\theta)
		\end{align*}
		\item[(iii)] If \Cref{ass:stability} holds, then
		$$
		W_1(\nu_u,\mu_\theta)
		\le  d_{1,\gamma}(U, X_\theta)
		\le \|\kappa\|_{L^2(\gamma)}\mathcal{L}(\theta)^{1/2}.
		$$
	\end{enumerate}
\end{theorem}

\begin{proof}
\begin{enumerate}
			
			\item[(i)] Write 
			 $a := e^{-\Phi/2}$, $a_\theta := e^{-\Phi_\theta/2}$, so that $Z = \|a^2\|_{L^1(\gamma)}$ and $Z_\theta = \|a_\theta^2\|_{L^1(\gamma)}$. Then
			\[
			\frac{e^{-\frac{\Phi}{2}}}{Z} - \frac{e^{-\frac{\Phi_\theta}{2}}}{Z_\theta}
			= \frac{a - a_\theta}{\sqrt{Z}}
			+ a_\theta \Bigl( \frac{1}{\sqrt{Z}} - \frac{1}{\sqrt{Z_\theta}} \Bigr),
			\]
			and, 
			\begin{align*}
				2 d_{\mathrm{H}}(\gamma^y, \gamma_\theta^y)^2
				&\le \frac{2}{Z} \|a - a_\theta\|_{L^2(\gamma)}^2
				+ 2 Z_\theta \Bigl( \frac{1}{\sqrt{Z}} - \frac{1}{\sqrt{Z_\theta}} \Bigr)^2 \\
				&\le \frac{2}{Z} \Bigl( \|a^2 - a_\theta^2\|_{L^1(\gamma)}
				+ \bigl| \|a_\theta^2\|_{L^1(\gamma)} - \|a^2\|_{L^1(\gamma)} \bigr| \Bigr)\\
				&\le \frac{4}{Z} \|a^2 - a_\theta^2\|_{L^1(\gamma)}^2 
			\end{align*}
			where we have used $(a+b)^2 \le 2(a^2 + b^2)$ in the first line, and $(a-b)^2\le |a^2-b^2|$ for any $a,b>0$ in the second.\\
			By Lemma 4.3, $\|a^2 - a_\theta^2\|_{L^1(\gamma)} \le  e^{-1/2} \|\Gamma^{-1/2}\| \|\mathcal{G} - \mathcal{G}_\theta\|_{L^1(\gamma;\R^J)}$, giving the first inequlaity. The second inequality then follows from Assumption 3.2.

			\item[(ii)] This follows from \Cref{thm:measure:level}.
			\item[(iii)] The first inequlaity holds by (2.3). The second inequlaity follows by Cauchy-Schwarz inequality.
		
		\end{enumerate}
\end{proof}

Combining (i) with (ii) and (iii), the posterior errors are bounded by
$\|\kappa\|_{L^2(\gamma)}\mathcal{L}(\theta)^{1/2}$: the physics-informed training loss 
controls the error of both surrogate posteriors.
Since the Hellinger distance controls expectations of functions with finite second
moments \cite{Dashti_Stuart2017},
\begin{equation}\label{eq:hellinger:qoi}
  \abs{\gamma^y(F)-\gamma^y_\theta(F)}\le2\big(\gamma^y(F^2)+\gamma^y_\theta(F^2)\big)^{1/2}
  \dH\big(\gamma^y,\gamma^y_\theta\big),
\end{equation}
part (ii) also bounds errors in posterior means and covariances of the parameter.

The constants in \Cref{thm:error:transfer} involve the evidence $Z(y)$, which is not
known. It can be bounded below by quantities computed with the surrogate.

\begin{corollary}[computable bounds]\label{cor:computable}
Under the assumptions of \Cref{thm:error:transfer}, including \Cref{ass:stability},  let
	$$
	\varepsilon_\theta :=\|\kappa\|_{L^2(\gamma)}\mathcal{L}(\theta)^{1/2},
	\qquad
	Z_\theta^-(y) := Z_\theta(y) - \ell\, \varepsilon_\theta .
	$$
	If $Z_\theta^-(y) > 0$, then
	$$
	d_{\mathrm{H}}(\gamma^y, \gamma_\theta^y)
	\le \frac{\ell\, \varepsilon_\theta}{Z_\theta^-(y)^{1/2}},
	\qquad
	|\nu^y(h) - \nu_\theta^y(h)|
	\le \frac{{\rm Lip}(h) + 2\ell\, \|h\|_\infty}{Z_\theta^-(y)}\,
	\varepsilon_\theta,
	$$
	the second for bounded Lipschitz $h$. All quantities on the right-hand sides involve only the surrogate, the loss and the stability constant.
	\end{corollary}

\begin{proof}
By the proof of \Cref{thm:error:transfer}(i) and (iii),
  $Z(y) \ge Z_\theta(y) - \ell\, d_{1,\gamma}(U, X_\theta) \ge Z_\theta^-(y)$, implying the result.
\end{proof}

\section{Algorithms}\label{Se:5}

The method has an offline and an online stage. The offline stage trains the neural
measure; it does not use the observations. The online stage samples the surrogate
posterior for given observations, and is repeated for each new data set.

\subsection{Offline stage: training the neural measure}

\begin{algorithm}[tbhp]
\caption{Offline training of the physics-informed neural measure}
\label{alg:offline}
\begin{algorithmic}[1]
\Require prior sampler for $\gamma$; encoder $\Enc$; architecture for $X_\theta$;
  sample sizes $M$ (parameters) and $M_D$, $M_{\Gamma}$ (collocation points);
  resampling periods $T_\xi\ge T_D$
\State initialise $\theta$
\For{$k=0,1,2,\dots$ until the stopping criterion is met}
  \If{$k\equiv0 \bmod T_\xi$} draw $\xi_1,\dots,\xi_M\sim\gamma$ and compute $\Enc(\xi_\ell)$
  \EndIf
  \If{$k\equiv0 \bmod T_D$} draw collocation points in $D$ and on $\Gamma_D$
  \EndIf
  \State evaluate the empirical loss $\Loss_M(\theta)$ of \cref{eq:loss:empirical}
  \State update $\theta$ by one optimiser step on $\Loss_M$
\EndFor
\State estimate $\Loss(\theta)$ on independent samples of $\xi$ and collocation points
\State \Return $X_\theta$ and the estimate of $\Loss(\theta)$
\end{algorithmic}
\end{algorithm}

\Cref{alg:offline} is the algorithm of \cite[Section 5]{ArampatzisKM:neuralmeasures}
with the random parameter drawn from the infinite-dimensional prior. As there, the
collocation points are resampled more frequently than the parameters, so that the
network first learns the structure of the equation and then generalises across
parameters.


\subsection{Online stage: sampling the surrogate posterior}

Since the surrogate is cheap to evaluate, any sampler can be used. We use the
preconditioned Crank--Nicolson (pCN) method \cite{CotterRobertsStuartWhite:2013},
which is well defined on $\Xi$ for Gaussian priors and whose acceptance rate does not
deteriorate as the truncation level of the Karhunen--Lo\`eve expansion increases
\cite{HairerStuartVollmer:2014}.

\begin{algorithm}[tbhp]
\caption{Online sampling of the surrogate posteriors with pCN}
\label{alg:pcn}
\begin{algorithmic}[1]
\Require observations $y$; trained $X_\theta$; Gaussian prior $\gamma=N(0,\Cov)$;
  step size $\beta\in(0,1]$; number of steps $K$
\State draw $\xi^{(0)}\sim\gamma$
\For{$k=0,\dots,K-1$}
  \State draw $w\sim\gamma$ and set $\xi'=\sqrt{1-\beta^2}\,\xi^{(k)}+\beta\,w$
  \State compute $a=\min\big\{1,\exp\big(\Phi_\theta(\xi^{(k)};y)-\Phi_\theta(\xi';y)\big)\big\}$
  \State set $\xi^{(k+1)}=\xi'$ with probability $a$, otherwise $\xi^{(k+1)}=\xi^{(k)}$
\EndFor
\State \Return parameter samples $\{\xi^{(k)}\}$ of $\gamma^y_\theta$ and state samples
  $\{X_\theta(\xi^{(k)})\}$ of $\nu^y_\theta$
\end{algorithmic}
\end{algorithm}

Each step of \Cref{alg:pcn} costs one evaluation of $X_\theta$ at one parameter and
of $\Obs$, instead of one solution of \cref{eq:RPDE}. The state samples are obtained at
no further cost, and by \cref{eq:surrogate:state:density} they are samples of the
state posterior even if only the measure $\mu_\theta$, and not the map, is of interest.
\subsection{The fully discrete sampler}\label{sec:pcn:discrete}

\Cref{alg:pcn} is formulated on $\Xi$: the iterates $\xi^{(k)}$ and the increments $w$
are random fields, and no discretisation of the parameter space is involved. We now
describe how it is computed. Throughout this section $\Xi$ is a separable Hilbert
space, $\gamma=N(0,\Cov)$ with $\Cov$ injective, and the neural model uses the
Karhunen--Lo\`eve encoder \cref{eq:KL:encoder},
\begin{equation}\label{eq:model:KL}
  X_\theta(\xi)=g_\theta\big(\cdot\,;\Enc_m(\xi)\big),\qquad \xi\in\Xi ,
\end{equation}
as in \Cref{sec:density}; other encoders are discussed in \Cref{rem:other:encoders}.

\subsubsection*{Coordinates}
For $z=(z_1,\dots,z_m)\in\R^m$ and $\xi\in\Xi$ let
\begin{equation}\label{eq:Tm:Pm}
  T_m z\coloneqq\sum_{k=1}^m\sqrt{\lambda_k}\,z_k\,\phi_k,\qquad
  P_m\coloneqq T_m\circ\Enc_m,\qquad Q_m\coloneqq I-P_m ,
\end{equation}
so that $P_m$ is the orthogonal projection of $\Xi$ onto
$\operatorname{span}\{\phi_1,\dots,\phi_m\}$, and $\Enc_m(T_m z)=z$. By \cref{eq:KL},
under $\gamma$ the coefficients $\Enc_m(\xi)$ and the remainder $Q_m\xi$ are
independent, with laws
\begin{equation*}
  \pushforward{\Enc_m}{\gamma}=\gamma_m=N(0,I_m)\qquad\text{and}\qquad
  \gamma_m^\perp\coloneqq\pushforward{Q_m}{\gamma}.
\end{equation*}
By \cref{eq:model:KL}, the surrogate potential \cref{eq:surrogate:potential} depends on
$\xi$ only through its first $m$ coefficients,
\begin{equation}\label{eq:phi:m}
  \Phi_\theta(\xi;y)=\varphi_\theta\big(\Enc_m(\xi);y\big),\qquad
  \varphi_\theta(z;y)\coloneqq\frac12\nG{y-\Obs\,g_\theta(\cdot\,;z)}^2,\quad z\in\R^m .
\end{equation}

\begin{proposition}[structure of the surrogate posterior]\label{prop:factorisation}
Let $X_\theta$ be of the form \cref{eq:model:KL} and let $\pi^y_\theta$ be the
probability measure on $\R^m$ with
\begin{equation}\label{eq:pi:m}
  \frac{\ud\pi^y_\theta}{\ud\gamma_m}(z)=\frac{e^{-\varphi_\theta(z;y)}}{Z_\theta(y)},
  \qquad Z_\theta(y)=\int_{\R^m}e^{-\varphi_\theta(z;y)}\,\gamma_m(\ud z).
\end{equation}
Then, if $\xi\sim\gamma^y_\theta$, the coefficients $\Enc_m(\xi)$ and the remainder
$Q_m\xi$ are independent, $\Enc_m(\xi)\sim\pi^y_\theta$ and $Q_m\xi\sim\gamma_m^\perp$.
Moreover,
\begin{equation}\label{eq:nu:m}
  \nu^y_\theta=\pushforward{g_\theta}{\pi^y_\theta}.
\end{equation}
\end{proposition}

\begin{proof}
Let $F:\R^m\times\Xi\to\R$ be bounded and measurable. By
\cref{eq:surrogate:posteriors}, \cref{eq:phi:m} and the independence of $\Enc_m(\xi)$
and $Q_m\xi$ under $\gamma$,
\begin{equation*}
  \int_\Xi F\big(\Enc_m(\xi),Q_m\xi\big)\,\gamma^y_\theta(\ud\xi)
  =\frac{1}{Z_\theta(y)}\int_{\R^m}\!\int_\Xi F(z,\eta)\,e^{-\varphi_\theta(z;y)}\,
  \gamma_m^\perp(\ud\eta)\,\gamma_m(\ud z).
\end{equation*}
The choice $F\equiv1$ gives the formula for $Z_\theta(y)$, and the right-hand side is
then the integral of $F$ with respect to $\pi^y_\theta\otimes\gamma_m^\perp$. Finally,
\cref{eq:nu:m} follows from $\nu^y_\theta=\pushforward{X_\theta}{\gamma^y_\theta}$ and
\cref{eq:model:KL}.
\end{proof}

Hence the observations change the law of the first $m$ coefficients only; the
remaining ones keep their prior law. In particular, a sample of $\gamma^y_\theta$ is
obtained from a sample $z$ of $\pi^y_\theta$ and an independent sample $\eta$ of
$\gamma_m^\perp$ as $\xi=T_mz+\eta$, and the state samples $g_\theta(\cdot\,;z)$ do not
involve $\eta$ at all.

\subsubsection*{The algorithm in coordinates}
Since $\Enc_m$ is linear, the coefficients of the proposal of \Cref{alg:pcn} are
$\Enc_m(\xi')=\sqrt{1-\beta^2}\,\Enc_m(\xi^{(k)})+\beta\,\Enc_m(w)$ with
$\Enc_m(w)\sim N(0,I_m)$, and by \cref{eq:phi:m} the acceptance probability depends on
these coefficients only. Therefore $z^{(k)}\coloneqq\Enc_m(\xi^{(k)})$ is itself a Markov
chain on $\R^m$, which is computed as follows:
\begin{enumerate}
\item[(i)] draw $z^{(0)}\sim N(0,I_m)$;
\item[(ii)] for $k=0,1,\dots$: draw $w\sim N(0,I_m)$, set
  $z'=\sqrt{1-\beta^2}\,z^{(k)}+\beta\,w$, and accept $z^{(k+1)}=z'$ with probability
  $\min\big\{1,\exp\big(\varphi_\theta(z^{(k)};y)-\varphi_\theta(z';y)\big)\big\}$;
  otherwise $z^{(k+1)}=z^{(k)}$;
\item[(iii)] return the samples $\{z^{(k)}\}$ of $\pi^y_\theta$ and the state samples
  $\{g_\theta(\cdot\,;z^{(k)})\}$ of $\nu^y_\theta$; if samples of the parameter field
  are required, return $\xi^{(k)}=T_mz^{(k)}+\eta^{(k)}$ with $\eta^{(k)}$ drawn
  independently from $\gamma_m^\perp$, or simply the truncated fields $T_mz^{(k)}$.
\end{enumerate}
This is \Cref{alg:pcn} written in the coordinates \cref{eq:Tm:Pm}; it is not a further
approximation. Each step requires $m$ standard normal variables and one evaluation of
$\varphi_\theta$. The only trace of the infinite-dimensional formulation is in the form
of the proposal, which preserves $\gamma_m$ for every $m$; for this reason the step
size $\beta$, and the resulting acceptance rate, need not be reduced as $m$ increases
\cite{CotterRobertsStuartWhite:2013,HairerStuartVollmer:2014}.

\subsubsection*{Evaluation of the potential}
For the Galerkin-type neural measures \cref{eq:galerkin:NO},
$g_\theta(\cdot\,;z)=\sum_{n}b^{(n)}_\theta(z)\,\psi_n$, and since $\Obs$ is linear,
\begin{equation*}
  \Obs\,g_\theta(\cdot\,;z)=\mathsf{A}\,b_\theta(z),\qquad
  \mathsf{A}\coloneqq\big[\Obs\psi_1\,\big|\cdots\big|\,\Obs\psi_M\big]\in\R^{J\times M}.
\end{equation*}
The matrix $\mathsf{A}$ is computed once, and one evaluation of $\varphi_\theta$ costs
one evaluation of the coefficient network $b_\theta$ and a product with $\mathsf{A}$;
no spatial grid enters the sampler. For the fully operator-based neural measures,
$\Obs\,g_\theta(\cdot\,;z)$ is computed by evaluating the network at the observation
points when $\Obs$ consists of point values, and by quadrature otherwise. The
normalising constant $Z_\theta(y)$, which enters the bounds of \Cref{cor:computable},
is estimated by Monte Carlo from \cref{eq:pi:m} with samples of $N(0,I_m)$.

\subsubsection*{The truncation of the parameter}
In \Cref{alg:offline} the parameters are sampled in the same coordinates:
$\xi_\ell=T_mz_\ell$ with $z_\ell\sim N(0,I_m)$, so that only one discretisation
parameter, $m$, is used for the parameter space. Since $X_\theta(P_m\xi)=X_\theta(\xi)$,
this amounts to training with the loss
\begin{equation}\label{eq:loss:m}
  \Loss^{(m)}(\theta)\coloneqq\norm{r_\theta\circ P_m}{L^2(\gamma)}^2
  =\int_{\R^m}r_\theta(T_mz)^2\,\gamma_m(\ud z),
\end{equation}
i.e., the residual is evaluated for the equation with the truncated parameter $P_m\xi$.
\section{Numerical experiments}\label{Se:6}

We consider two inverse problems in which a neural model trained without solution
data replaces the solver in the likelihood: one with a finite-dimensional parameter,
which connects with \cite{ArampatzisKM:neuralmeasures}, and one in which the parameter
is a random field. In both, the question is how close the surrogate posterior
$\gamma^y_\theta$ is to the posterior $\gamma^y$ computed with a numerical solver, for
the same data and the same sampling algorithm, and how this depends on the size
of the noise.

Throughout, $\Gamma=\sigma^2I$. For a scalar quantity $h$ of the parameter, i.e., a
component of $\xi$ or the value of $\xi$ at a point, the \emph{shift} is the distance
between the means of $h$ under $\gamma^y_\theta$ and under $\gamma^y$, in units of the
standard deviation of $h$ under $\gamma^y$, and the \emph{width ratio} is the ratio of
the two standard deviations. The \emph{coverage} is the frequency with which the
interval between the $5\%$ and $95\%$ posterior quantiles of $h$ contains the value
of $h$ for the parameter which generated the data. The convergence of the chains is
monitored with the rank-normalised split $\widehat R$ of \cite{VehtariEtAl:2021}.

We also report the Hellinger distance $\dH(\gamma^y,\gamma^y_\theta)$, which is
the quantity bounded in \cref{eq:thm:ii}. With $D_\theta=\Phi-\Phi_\theta$ as in
\Cref{prop:KL}, the density of $\gamma^y$ with respect to $\gamma^y_\theta$ is
proportional to $e^{-D_\theta}$, so that
\begin{equation*}
  \dH\big(\gamma^y,\gamma^y_\theta\big)^2
  =1-\Big(\int_\Xi e^{-D_\theta/2}\,\ud\gamma^y_\theta\Big)^{1/2}
  \Big(\int_\Xi e^{D_\theta/2}\,\ud\gamma^y\Big)^{1/2}.
\end{equation*}
The normalising constants of the two posteriors cancel in this product. Each integral
is estimated with 4000 samples of the corresponding posterior. The standard error of
the estimate, obtained by resampling the chains, is below $0.03$ when enough samples
fall where both posteriors have mass. When the effective sample size of the weights
$e^{\mp D_\theta/2}$ is below 10 in one of the two averages, the estimate shows only
that the distance is close to one, and we report it as above $0.95$.

\subsection{A bistable ordinary differential equation}\label{sec:num:bistable}

\begin{figure}[t]
\centering
\includegraphics[width=\textwidth]{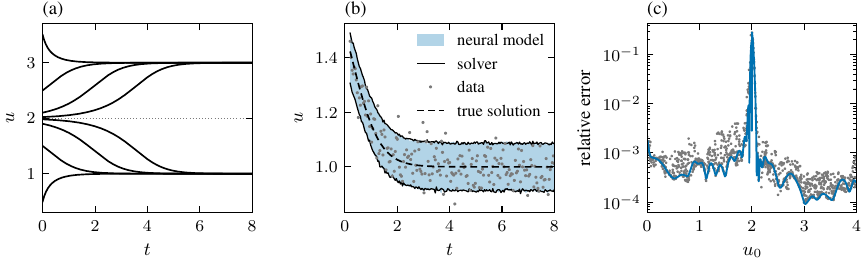}
\caption{Bistable equation. (a) Solutions of \cref{eq:bistable} for $r=1$ and
different values of $u_0$. (b) Data for $u_0=1.5$ and $\sigma=0.05$, the solution
which generated them, and the $5$--$95\%$ posterior predictive band computed with the
solver (lines) and with the neural model (shaded). (c) Relative error of the neural
model for single parameters against $u_0$: for $r=1$ on a fine grid of $u_0$ (line)
and for 1000 samples of the prior (dots).}
\label{fig:bistable:data}
\end{figure}

We consider, as in \cite{ArampatzisKM:neuralmeasures}, the equation
\begin{equation}\label{eq:bistable}
  u'(t)=-r\,(u-1)(u-2)(u-3),\qquad u(0)=u_0,
\end{equation}
which has the stable equilibria $u=1$ and $u=3$ and the unstable equilibrium $u=2$
(\Cref{fig:bistable:data}(a)). The parameter is $\xi=(u_0,r)$, with the uniform
prior on $(0,4)\times(0.8,1.2)$, and the observations are $J=200$ values of $u$ at
equidistant times in $[0.2,8]$, generated with $r=1$. The noise level $\sigma$ is
treated as unknown as well, with a log-uniform prior on $(10^{-4},1)$, i.e., with
$\log\sigma$ uniformly distributed, and is sampled together with $\xi$.

The neural model is the fully network-based one of
\cite[Section 3.1]{ArampatzisKM:neuralmeasures}, $X_\theta(\xi)(t)=g_\theta(t;u_0,r)$,
with five hidden layers of 32 units. It is trained with \Cref{alg:offline} on the
residual of \cref{eq:bistable} and the initial condition, with 300 times and 300
parameters, resampled every 50 iterations, and 1000 iterations of L-BFGS. Half of the
parameters are drawn with $u_0\in[1.8,2.2]$, where the solution depends most strongly
on $u_0$. The error of the model is measured, relative to the solution, by
\[
  \bigg(\sum_{i=1}^{N}\sum_{k=1}^{K}
  \abs{X_\theta(\xi_i)(t_k)-U(\xi_i)(t_k)}^2\bigg)^{1/2}
  \bigg(\sum_{i=1}^{N}\sum_{k=1}^{K}\abs{U(\xi_i)(t_k)}^2\bigg)^{-1/2},
\]
with $N=1000$ samples $\xi_i$ and $K=100$ times $t_k$ in $(0,8]$. For samples of the
prior it is $2.2\%$, and for samples with $u_0$ restricted to $[1.8,2.2]$, the
neighbourhood of the unstable equilibrium, it is $8\%$. Both values are dominated by
the few samples close to $u_0=2$. This is seen in \Cref{fig:bistable:data}(c), which
shows the same ratio for single parameters: the error is below $1\%$ except in a
narrow neighbourhood of $u_0=2$, where it exceeds $10\%$.

The reference posterior is computed with an explicit Runge--Kutta method of order eight
with relative tolerance $10^{-10}$, which also generates the data. The unknowns are only
three, so that the robustness of \Cref{alg:pcn} with respect to the dimension is not
needed here, and both posteriors are sampled with the affine-invariant ensemble sampler
\cite{GoodmanWeare:2010, ForemanMackeyEtAl:2013}, which requires no tuning and applies
directly to these priors, with 32 walkers started around the maximum a posteriori
estimate. The chains have 3000 steps, and up to 13\,000 in the comparison of noise levels
below. In all cases $\widehat R\le1.03$, with the walkers taken as chains, and the
effective sample size is at least 1600. The Monte Carlo error of a shift is then at most
$0.03$ standard deviations.

\subsubsection*{Dependence on the noise level}
How accurate must the model be for the surrogate posterior to be close to the solver
posterior? In the bounds of \Cref{thm:error:transfer} the error of the model appears divided by
the noise level, since $\norm{\Gamma^{-1/2}}{}=1/\sigma$, and we examine whether this
dependence is observed. Let $\varepsilon$ denote the root mean square error of the
model at the observation times, for the parameter $\xi^\dagger$ which generated the
data,
\begin{equation}\label{eq:eps:bistable}
  \varepsilon\coloneqq J^{-1/2}\,\abs{\PtO(\xi^\dagger)-\PtO_\theta(\xi^\dagger)} ,
\end{equation}
where $\abs{\cdot}$ is the Euclidean norm in $\R^J$. The factor $J^{-1/2}$ makes
$\varepsilon$ comparable to $\sigma$. Indeed, the norm of a vector with $J$ entries
of the same size grows like $\sqrt J$ with the number of observations, although the
error in each observation does not. In the same way the noise $\eta$ has norm about
$\sqrt J\,\sigma$. Hence $\varepsilon/\sigma$ compares the error of the model in one
observation with the noise in one observation.

\begin{figure}[t]
\centering
\includegraphics[width=\textwidth]{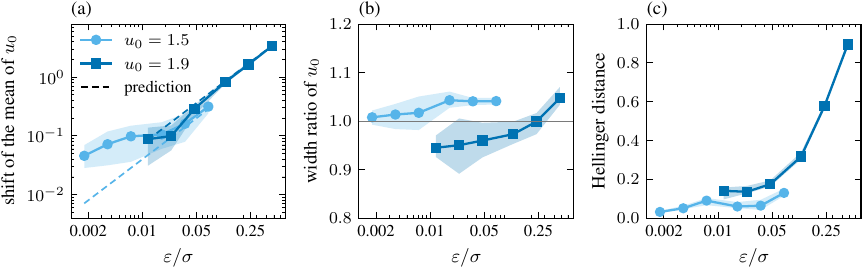}
\caption{Bistable equation: (a) shift of the posterior mean of $u_0$, (b) width ratio
of the surrogate posterior with respect to the solver posterior, and (c)
Hellinger distance between the two posteriors, against $\varepsilon/\sigma$. Lines
with markers: median over 70 data sets, and over 20 in (c). Shaded: the range
between the quartiles. Dashed lines: the first-order prediction
$c\,\sqrt J\,\varepsilon/\sigma$ for each $u_0$.}
\label{fig:bistable:noise}
\end{figure}

We consider $u_0=1.5$ and $u_0=1.9$. For each of them the error $\varepsilon$ of the
model is fixed (\Cref{tab:bistable}), and we decrease the noise level $\sigma$ in six
steps from $0.2$ to $0.005$, so that the ratio $\varepsilon/\sigma$ increases.
\Cref{fig:bistable:noise} shows the outcome, for 70 data sets at each noise level. The
shift of the posterior mean of $u_0$ grows with $\varepsilon/\sigma$ and approaches,
at the smaller noise levels, the first-order prediction derived below, which is
proportional to $\varepsilon/\sigma$, while the width of the posterior remains within
$6\%$. The coverage is lost accordingly: for $u_0=1.9$ and the smallest noise level the
$90\%$ interval of the surrogate posterior contains the true $u_0$ in $6\%$ of the data
sets, against $91\%$ for the solver posterior. The Hellinger distance between the two
posteriors grows in the same way (\Cref{fig:bistable:noise}(c)): for $u_0=1.9$ it is
below $0.2$ at the three larger noise levels and about $0.9$ at the smallest one.

The factor $\sqrt J$ has a simple origin. Let $A\in\R^{J\times2}$ be the Jacobian of
$\PtO$ at $\xi^\dagger$, and $e\coloneqq\PtO(\xi^\dagger)-\PtO_\theta(\xi^\dagger)$ the
vector in \cref{eq:eps:bistable}. In the Laplace approximation with the Gauss--Newton
Hessian, and for fixed $\sigma$, the solver posterior is Gaussian with covariance
$\sigma^2(A^\top A)^{-1}$. Neglecting the derivative of $\PtO-\PtO_\theta$ at
$\xi^\dagger$, the surrogate posterior has the same covariance and a mean displaced by
$(A^\top A)^{-1}A^\top e$. Since $A^\top A$ and $A^\top e$ are sums of $J$ terms, the
standard deviation is of order $\sigma/\sqrt J$, while the displacement of the mean does
not decrease with $J$. The shift is therefore $c\,\sqrt J\,\varepsilon/\sigma$, where
$c\le1$ depends on the alignment of $e$ with the columns of $A$. Here $c=0.51$ for
$u_0=1.9$ and $c=0.28$ for $u_0=1.5$, which gives the dashed lines of
\Cref{fig:bistable:noise}. The model must thus be accurate relative to $\sigma/\sqrt J$,
and not relative to $\sigma$. The neglected derivative adds a contribution which
does not decrease with $\varepsilon/\sigma$. The two posteriors respond differently to
the noise in the data, by an amount proportional to $\sigma$, which in units of the
standard deviation is of the order of the relative error of the Jacobian of the model.
This is consistent with the shift at the larger noise levels, which stays above the
prediction.

\subsubsection*{Approaching the unstable equilibrium}
\begin{figure}[t]
\centering
\includegraphics[width=\textwidth]{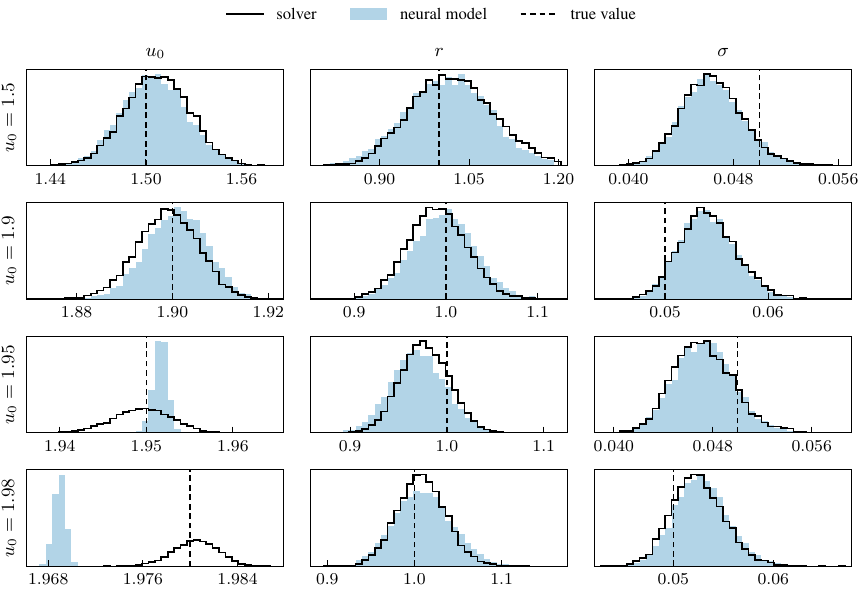}
\caption{Bistable equation, $\sigma=0.05$: marginal posteriors of $u_0$, $r$ and
$\sigma$ for a typical data set of each case, computed with the solver (line)
and with the neural model (shaded), as the true $u_0$ approaches the unstable
equilibrium (top to bottom). The dashed lines mark the true values. The data set
is the one whose shift and width ratio of $u_0$ are closest to the medians of
\Cref{tab:bistable}, among those for which the $90\%$ intervals of the solver
posterior contain the true values.}
\label{fig:bistable:marginals}
\end{figure}

A second mechanism appears as $u_0$ approaches $2$. The time which the solution spends
near the unstable equilibrium grows like $\log(1/\abs{u_0-2})$, so that the
sensitivity of the solution with respect to $u_0$ is unbounded, and the solver
posterior of $u_0$ narrows accordingly: for $\sigma=0.05$ its standard deviation is
$0.021$, $0.006$, $0.004$ and $0.002$ for $u_0=1.5$, $1.9$, $1.95$ and $1.98$.
\Cref{tab:bistable} summarises 200 data sets for each value, and
\Cref{fig:bistable:marginals} shows one of them. Up to $u_0=1.9$ the two posteriors
agree. For $u_0=1.95$ the surrogate posterior of $u_0$ is about four times too
narrow, and for $u_0=1.98$ it lies about six standard deviations away from the solver
posterior and excludes the true value in all 200 data sets. The posterior of $r$ is
much less affected: its median shift is at most $0.26$ and its median width ratio at
most $1.22$.

This failure is not visible in the output of the sampler. The chains converge, and
the posterior of $\sigma$ coincides with that of the solver, which means that the
model fits the data as well as the solver does, at a shifted $u_0$. The error near
the unstable equilibrium is thus an error of the map $X_\theta$, and not of the
family of trajectories which it generates. This is the distinction made in
\Cref{rem:which:posterior}: the trajectory which generated the data is reproduced,
and what fails is the recovery of the parameter, for which the map itself must be
accurate.

\begin{table}[t]
\centering
\setlength{\belowcaptionskip}{6pt}
\caption{Bistable equation, $\sigma=0.05$: surrogate posterior of $u_0$ against the
solver posterior, over 200 data sets. The shift and the width ratio are reported by
their median, with the maximum of the shift in parentheses. The error $\varepsilon$
is given by \cref{eq:eps:bistable}. The Hellinger distance $\dH$ is the mean
over the first 20 data sets.}
\label{tab:bistable}
\small
\begin{tabular}{lcccccc}
\hline
$u_0$ & $\varepsilon$ & shift & width ratio & coverage, solver & coverage, surrogate
 & $\dH$ \\
\hline
$1.5$  & $3.6\cdot10^{-4}$ & $0.10$ $(0.37)$ & $1.02$ & $0.92$ & $0.92$ & $0.09$ \\
$1.9$  & $2.4\cdot10^{-3}$ & $0.29$ $(0.58)$ & $0.97$ & $0.93$ & $0.90$ & $0.17$ \\
$1.95$ & $2.9\cdot10^{-3}$ & $0.61$ $(2.37)$ & $0.24$ & $0.87$ & $0.88$ & $0.85$ \\
$1.98$ & $1.7\cdot10^{-1}$ & $5.94$ $(9.93)$ & $0.26$ & $0.90$ & $0.00$ & $>0.95$ \\
\hline
\end{tabular}
\end{table}

\subsection{Darcy flow with a log-normal coefficient}\label{sec:num:darcy}

The second problem is the recovery of the random field $\xi$ in
\begin{equation}\label{eq:darcy}
  -\nabla\cdot\big(e^{\xi}\nabla u\big)=1\quad\text{in } D=(0,1)^2,\qquad
  u=0\quad\text{on }\partial D,
\end{equation}
from $J=25$ values of $u$ at a $5\times5$ array of points, with $\sigma$ known. The
prior $\gamma$ is the centred Gaussian measure with squared-exponential covariance,
correlation length $0.25$ and variance $0.5$. It is represented by its first $m=32$
Karhunen--Lo\`eve modes, which carry $99.9\%$ of the variance, so that $\xi=T_mz$
with $z\sim N(0,I_m)$ in the notation of \Cref{sec:pcn:discrete}. We call the law of
$T_mz$ the \emph{truncated prior}. The parameters $\xi^\dagger$ which generate the
data are samples of the full random field, and the data are computed on a
$63\times63$ grid, finer than the one used in the inversion. The solution $u$ is of
order $0.1$.

We compare three posteriors, all with the truncated prior. The \emph{reference}
posterior uses a finite element solver with bilinear elements on a $32\times32$
grid. The other two are surrogate posteriors $\gamma^y_\theta$ of
\cref{eq:surrogate:posteriors}, for two neural models $X_\theta$. In both, the
encoder $\Enc$ returns the values of $\xi$ at the nodes of this grid.

The first model is a Galerkin-type model of the form \cref{eq:galerkin:NO},
\begin{equation}\label{eq:darcy:galerkin}
  X_\theta(\xi)=s\sum_{n=1}^{900}b_\theta^{(n)}\big(\Enc(\xi)\big)\,\psi_n ,
\end{equation}
where $\psi_n$ are the basis functions of the finite element space at the $900$
interior nodes, and $b_\theta:\R^{1024}\to\R^{900}$ is a network with two hidden
layers of 128 units and the hyperbolic tangent as activation. The constant
$s=0.1$ is a fixed scaling: the solution is of order $0.1$, so that the network itself
produces values of order one. The model takes its values in the space in which the
solver computes, and it satisfies the boundary condition exactly.

The second model, which we call the \emph{fully neural model}, has the
architecture of a deep operator network \cite{lu2021learning},
\begin{equation}\label{eq:darcy:model}
  X_\theta(\xi)(x)=16\,x_1(1-x_1)\,x_2(1-x_2)\,s\,\Big(b_\theta^{(0)}+\sum_{n=1}^{M}
  b_\theta^{(n)}\big(\Enc(\xi)\big)\,t_\theta^{(n)}(x)\Big),
\end{equation}
with $M=128$ and a trainable constant $b_\theta^{(0)}$. This is a fully
operator-based neural model in the sense of \Cref{sec:constructions}: it is of the
form \cref{eq:NO:encoder}, with $g_\theta$ a sum of products of a network in
$\Enc(\xi)$ and a network in $x$, and its basis functions are learned and not
fixed. The branch network
$b_\theta:\R^{1024}\to\R^M$ maps the values of $\xi$ at the nodes to $M$
coefficients, the trunk network $t_\theta:\R^2\to\R^M$ maps the point $x$ to the
values of $M$ functions, and the two are combined by an inner product. The branch
network has two hidden layers and the trunk network three, all with 128 units and the
hyperbolic tangent as activation. The polynomial factor vanishes on $\partial D$, so
that this model satisfies the boundary condition exactly as well, i.e.,
$X_\theta(\xi)\in H^1_0(D)$ for every $\theta$. The constant $16$ normalises the
factor to $1$ at the centre of $D$, and $s$ is the scaling of
\cref{eq:darcy:galerkin}.

Both models are trained without solution data, by minimising the energy of
\cref{eq:darcy} instead of the residual, as in the deep Ritz method
\cite{e2017deep}. The energy contains no boundary term, which is why the models are
built to satisfy the boundary condition exactly. This is also the assumption under
which the energy controls the error, see \Cref{rem:energy}. For the Galerkin model
the energy is computed with the quadrature of the finite element method. For the
fully neural model the integral over $D$ is estimated with one uniformly distributed
point in each cell of a $22\times22$ partition of $D$. In both cases we use
300\,000 iterations of Adam, with 200 samples of the random field and a learning
rate which decreases from $10^{-3}$ to $10^{-4}$. Among the iterates we keep the one
with the smallest energy on 20 fixed test fields, so that no solution of
\cref{eq:darcy} enters the training. The Galerkin model was also trained with the
residual of the finite element equations as loss. This gave a less accurate model,
and the one trained with the energy is used.

The error of each model is measured with respect to the finite element solver, over
1000 samples of the truncated prior: its relative error in the Euclidean norm over
the samples and the nodes of the grid, and its root mean square error at the
observation points,
\begin{equation}\label{eq:eps:darcy}
  \bar\varepsilon\coloneqq J^{-1/2}\,\norm{\PtO-\PtO_\theta}{L^2(\gamma;\R^J)} .
\end{equation}
The bar distinguishes this average over the prior from the error
\cref{eq:eps:bistable} at the parameter which generated the data. Both are given in
\Cref{tab:darcy:models}.

\begin{table}[t]
\centering
\setlength{\belowcaptionskip}{6pt}
\caption{Darcy flow: errors of the two neural models with respect to the solver,
over 1000 samples of the truncated prior.}
\label{tab:darcy:models}
\small
\begin{tabular}{lcc}
\hline
model & relative error & $\bar\varepsilon$ \\
\hline
Galerkin model \cref{eq:darcy:galerkin} & $2.8\%$ & $1.5\cdot10^{-3}$ \\
fully neural model \cref{eq:darcy:model} & $3.8\%$ & $2.1\cdot10^{-3}$ \\
\hline
\end{tabular}
\end{table}

\begin{remark}[training with the energy]\label{rem:energy}
The models are trained with the energy of \cref{eq:darcy} and not with the residual
loss \cref{eq:loss}. The excess of the energy over its minimal value is half of
the mean squared error of the model in the energy norm, so that minimising the
energy minimises this error.

For $\xi\in L^\infty(D)$ and $v,w\in H^1_0(D)$ let
\begin{equation*}
  \EE_\xi(v)\coloneqq\int_D\Big(\frac12\,e^{\xi}\abs{\nabla v}^2-v\Big)\ud x,
  \qquad \norm{w}{\xi}^2\coloneqq\int_De^{\xi}\abs{\nabla w}^2\,\ud x .
\end{equation*}
The solution satisfies $\int_De^{\xi}\nabla U(\xi)\cdot\nabla w\,\ud x=\int_Dw\,\ud x$
for all $w\in H^1_0(D)$. In the expansion of $\EE_\xi$ around $U(\xi)$ the linear
term therefore vanishes, and
\begin{equation}\label{eq:energy:id}
  \EE_\xi(v)-\EE_\xi\big(U(\xi)\big)=\frac12\,\norm{v-U(\xi)}{\xi}^2
  \qquad\text{for all } v\in H^1_0(D).
\end{equation}
The loss is $\Loss_{\EE}(\theta)\coloneqq\int_\Xi\EE_\xi\big(X_\theta(\xi)\big)\,
\gamma(\ud\xi)$, estimated as in \cref{eq:loss:empirical}. Its minimal value over all
maps, $\Loss_{\EE}^*$, is attained at $U$. Both models satisfy the boundary
condition, so that \cref{eq:energy:id} applies with $v=X_\theta(\xi)$, and
integration over $\xi$ gives
\begin{equation*}
  \Loss_{\EE}(\theta)-\Loss_{\EE}^*
  =\frac12\int_\Xi\norm{X_\theta(\xi)-U(\xi)}{\xi}^2\,\gamma(\ud\xi).
\end{equation*}
The analysis of this case will not be pursued further herein.
\end{remark}

\subsubsection*{The sampler}
All posteriors are sampled in the coordinates $z$ of \Cref{sec:pcn:discrete}. In
these the prior is $N(0,I_m)$, and each posterior has a density proportional to
$e^{-\varphi(z;y)}$ with respect to it, where $\varphi(z;y)$ is the potential of the
posterior at hand evaluated at $\xi=T_mz$: $\Phi_\theta(T_mz;y)$ for a surrogate
posterior and $\Phi(T_mz;y)$, computed with the solver, for the reference one.

The proposal of \Cref{alg:pcn} contracts the current state towards the mean of the
prior and adds noise with the covariance of the prior. This is efficient as long as
the posterior resembles the prior, which is not the case here. For $\sigma=10^{-3}$
the posterior of the leading coefficient $z_1$ is displaced from the prior mean by
almost three prior standard deviations, and is about seventy times narrower than the
prior (\Cref{fig:darcy:coefficients}). Only very small steps $\beta$ would then be
accepted. We therefore build the proposal around a Gaussian approximation
$N(\bar z,LL^\top)$ of the posterior instead of the prior,
\begin{equation}\label{eq:darcy:proposal}
  z'=\bar z+\sqrt{1-\beta^2}\,(z-\bar z)+\beta\,Lw,\qquad w\sim N(0,I_m),
\end{equation}
i.e., the state is contracted towards $\bar z$ and the noise has covariance
$LL^\top$. This proposal is reversible with respect to $N(\bar z,LL^\top)$ and not
with respect to the prior, and the acceptance probability has to be modified
accordingly. The posterior has a density proportional to $e^{-\varkappa}$ with
respect to $N(\bar z,LL^\top)$, where
\begin{equation}\label{eq:darcy:kappa}
  \varkappa(z)\coloneqq\varphi(z;y)+\frac12\abs{z}^2
  -\frac12\abs{L^{-1}(z-\bar z)}^2 ,
\end{equation}
and $z'$ is accepted with probability
$\min\{1,\exp(\varkappa(z)-\varkappa(z'))\}$. The first two terms of
\cref{eq:darcy:kappa} are, up to a constant, minus the logarithm of the density of
the posterior, and the third one is the logarithm of the density of
$N(\bar z,LL^\top)$: $\varkappa$ measures by how much the posterior differs from its
Gaussian approximation. If the two coincided, $\varkappa$ would be constant and every
proposal would be accepted. For $\bar z=0$ and $L=I_m$ we have $\varkappa=\varphi$
and recover \Cref{alg:pcn}. For any fixed $\bar z$ and $L$ the chain leaves the
posterior invariant, so that the quality of the approximation affects the efficiency
of the sampler but not its limit. Here $m$ is fixed. A proposal of this form keeps
the robustness of \Cref{alg:pcn} with respect to $m$ if the Gaussian measure differs
from the prior only in a fixed number of leading coordinates, those which the data
determine. This is the sampling algorithm of \cite{PinskiEtAl:2015}, where the
Gaussian measure is obtained by minimising the relative entropy. In our case it is
fitted to pilot runs.

Here $\bar z$ and $LL^\top$ are the mean and the covariance of the samples of the
second half of a pilot run, which is then discarded. They are fixed during the run
which produces the samples. For each surrogate posterior we use three pilot runs, the
first with the prior, $\bar z=0$ and $L=I_m$, and each of the others with the
Gaussian measure fitted to the previous one. The reference chains are started from
chains computed with a neural model, which are cheap, and with the Gaussian measure
fitted to them. For this we use the chains of \Cref{rem:aem} below. The choice
affects only the efficiency of the sampler. Two short pilot runs with the solver
follow, so that most of the exploration is done with the model. In all cases we run
64 chains, and $\beta\le1$ is adapted during the burn-in towards an acceptance rate
of $0.25$ and fixed afterwards. The final runs have 3000 to 24\,000 steps for the
surrogate posteriors and 500 to 10\,000 steps for the reference posterior, the longer
ones for the smaller noise levels.

\subsubsection*{The reference posterior}
\begin{figure}[t]
\centering
\includegraphics{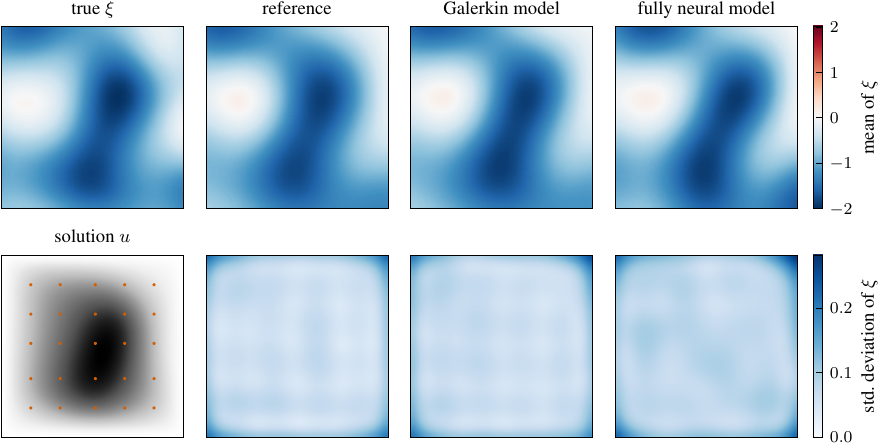}
\caption{Darcy flow, $\sigma=10^{-3}$. Left column: the true $\xi$ (top) and the
solution $u$ with the observation points (bottom). Other columns: posterior mean
(top) and standard deviation (bottom) of $\xi$ for the reference posterior, computed
with the solver, and for the two surrogate posteriors.}
\label{fig:darcy:fields}
\end{figure}

\begin{figure}[t]
\centering
\includegraphics[width=\textwidth]{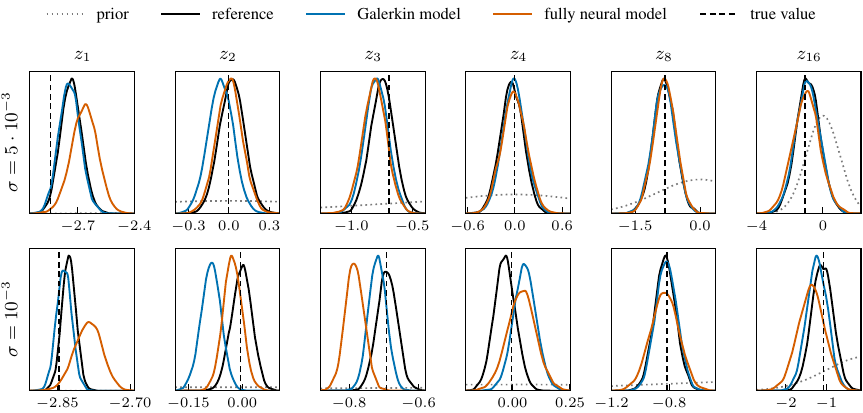}
\caption{Darcy flow: marginal posteriors of the coefficients $z_k$,
$k=1,2,3,4,8,16$, for the reference posterior and the two surrogate
posteriors, for
$\sigma=5\cdot10^{-3}$ (top) and $\sigma=10^{-3}$ (bottom), with the prior density
and the coefficients of the projection of the true field.}
\label{fig:darcy:coefficients}
\end{figure}

For $\sigma=10^{-3}$ the data reduce the pointwise standard deviation of $\xi$ from
the prior value $0.71$ to about $0.07$ on average, and the posterior mean is within
$6\%$ of the true field in the root mean square over the grid
(\Cref{fig:darcy:fields}). The solution depends on $\xi$
non-locally, and the data determine the large scales: the leading coefficients $z_k$
are sharply determined, while the higher ones stay closer to the prior
(\Cref{fig:darcy:coefficients}).

\subsubsection*{Dependence on the noise level} 
\begin{figure}[t]
\centering
\includegraphics[width=\textwidth]{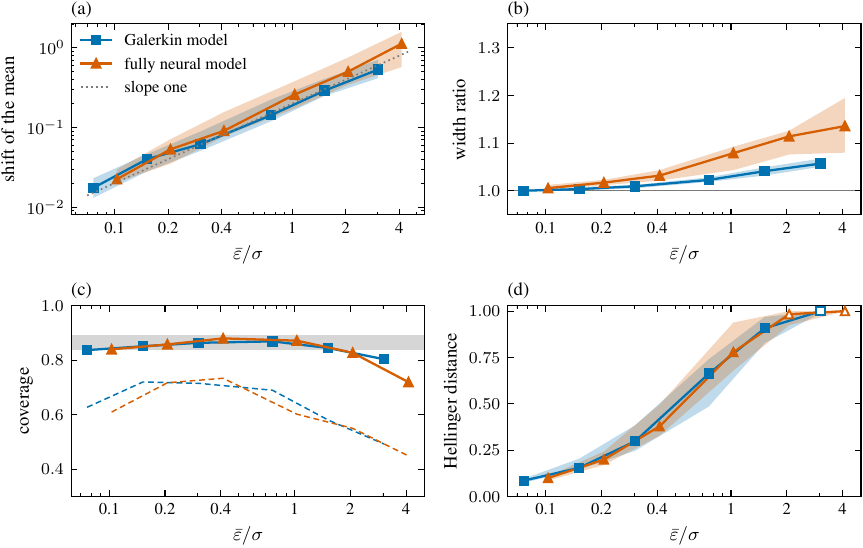}
\caption{Darcy flow: (a) shift of the posterior mean and (b) width ratio of the two
surrogate posteriors with respect to the reference posterior, (c) coverage of the
true field by their $90\%$ intervals, and (d) Hellinger distance to the
reference posterior, against $\bar\varepsilon/\sigma$, with
$\bar\varepsilon$ the error \cref{eq:eps:darcy} of each model. Lines with
markers: median over 20 true fields, and mean in (c). Shaded: the range between the
quartiles. The dotted line in (a) has slope one. Dashed lines in (c): the least
favourable field. The grey band is the range of the coverage of the reference
posterior over the six noise levels. Open markers in (d): the distance is above
$0.95$.}
\label{fig:darcy:noise}
\end{figure}

Does the dependence on
$\varepsilon/\sigma$ found for the bistable equation persist when the parameter is a
random field, and is it the same for the two models? \Cref{tab:darcy} and
\Cref{fig:darcy:noise} report the accuracy of the two surrogate posteriors for six noise
levels and 20 true fields. Relative to the size of the solution, the noise
decreases from about $20\%$ to $0.5\%$. As for the bistable equation there is no
threshold, but a steady growth. For both models the shift of the posterior mean grows
roughly in proportion to $\bar\varepsilon/\sigma$, with a factor between $0.2$ and
$0.3$. At the three larger noise levels both surrogate posteriors are close to the
reference: the shift is below $0.1$ standard deviations, the width is within $4\%$ and
the coverage is the same. At the smallest noise level the shift exceeds half a standard
deviation, and the coverage of the surrogate posteriors falls below that of the
reference. The width, in contrast, is overestimated by at most $14\%$. The Galerkin
model, which is the more accurate of the two, gives the closer posterior at every noise
level. Against $\bar\varepsilon/\sigma$ the two models follow similar curves, that
of the fully neural model lying somewhat higher at the smaller noise levels
(\Cref{fig:darcy:noise}).

As measures, the surrogate posteriors are further from the reference than these numbers
suggest (\Cref{fig:darcy:noise}(d)). At the largest noise level, where the shift is below
$0.03$, the Hellinger distance is already about $0.1$ for both models, and at
$\sigma=5\cdot10^{-3}$ it is $0.30$ for the Galerkin model and $0.38$ for the
fully neural model. At the smallest noise level it is close to one for both models. The
Hellinger distance compares the $32$ coefficients together, and is therefore larger than
the shift of a single quantity suggests.

More data make the displacement worse. For the true field of
\Cref{fig:darcy:fields,fig:darcy:coefficients} and $\sigma=10^{-3}$, with $7\times7$
observation points in place of $5\times5$, the shift of both models about doubles. The
coverage falls to $0.70$ for the Galerkin model and to $0.62$ for the fully neural model,
against $0.96$ for the reference. As in the first problem the chains give no warning. We
have $\widehat R\le1.03$ for the surrogate posteriors and $\widehat R\le1.05$ for
the reference one in all the cases of \Cref{tab:darcy}, with effective sample sizes of at
least 1500 and 990, respectively.

\begin{remark}[approximation error model]\label{rem:aem}
A standard way to account for the error of a surrogate is the approximation error
model of \cite{KaipioSomersalo:2005}. With $e(\xi)\coloneqq\PtO(\xi)-
\PtO_\theta(\xi)$ and $\eta\sim N(0,\Gamma)$ the noise, the data satisfy
$y=\PtO_\theta(\xi)+e(\xi)+\eta$. The error $e(\xi)$ is not available without the
solver, and it is replaced by a Gaussian random variable which is independent of
$\xi$ and of $\eta$ and has the mean $\bar e$ and the covariance $C_e$ of $e$ under the
prior. These are estimated once from 1000 samples of the prior, i.e., with 1000
solutions of \cref{eq:darcy}. The sum of this variable and $\eta$ is Gaussian with
mean $\bar e$ and covariance $\Gamma+C_e$, so that the potential becomes
\begin{equation*}
  \frac12\,\abs{(\Gamma+C_e)^{-1/2}\big(y-\bar e-\PtO_\theta(\xi)\big)}^2 ,
\end{equation*}
that is, $y$ is replaced by $y-\bar e$ and $\Gamma$ by $\Gamma+C_e$ in $\Phi_\theta$: the
error of the model is treated as additional noise of the size which it has on average
over the prior. We repeated the computations of \Cref{tab:darcy} for both models with
this potential, for five of the fields. At the larger noise levels the result
changes little. At the smaller ones the coverage is restored, but the shift of the mean
remains, and the posterior becomes considerably wider than the reference one, more so for
the less accurate model. The statistics of the error are those of the prior and cannot
describe the error at the particular parameter. The correction thus exchanges the bias
for a loss of information.
\end{remark}

\begin{table}[t]
\centering
\setlength{\belowcaptionskip}{6pt}
\caption{Darcy flow: the two surrogate posteriors against the reference posterior as
the noise level decreases, for 20 true fields. The shift and the width ratio
are averages over the grid. They are reported, as the Hellinger distance $\dH$, by
their median over the fields. The coverage is that of the true field by the $90\%$
interval, averaged over the fields, and `ref.' is the reference posterior.}
\label{tab:darcy}
\small
\setlength{\tabcolsep}{4.5pt}
\begin{tabular}{cc@{\quad\ }ccccc@{\quad\ }ccccc}
\hline
 & ref. & \multicolumn{5}{c@{\quad\ }}{Galerkin model}
 & \multicolumn{5}{c}{fully neural model} \\
$\sigma$ & coverage & $\bar\varepsilon/\sigma$ & shift & width & coverage & $\dH$
 & $\bar\varepsilon/\sigma$ & shift & width & coverage & $\dH$ \\
\hline
$2\cdot10^{-2}$ & $0.84$ & $0.08$ & $0.02$ & $1.00$ & $0.84$ & $0.09$
                & $0.10$ & $0.02$ & $1.01$ & $0.84$ & $0.10$ \\
$10^{-2}$       & $0.85$ & $0.15$ & $0.04$ & $1.00$ & $0.85$ & $0.15$
                & $0.21$ & $0.05$ & $1.02$ & $0.86$ & $0.20$ \\
$5\cdot10^{-3}$ & $0.87$ & $0.30$ & $0.06$ & $1.01$ & $0.86$ & $0.30$
                & $0.41$ & $0.09$ & $1.03$ & $0.88$ & $0.38$ \\
$2\cdot10^{-3}$ & $0.88$ & $0.76$ & $0.14$ & $1.02$ & $0.87$ & $0.66$
                & $1.0$  & $0.26$ & $1.08$ & $0.87$ & $0.78$ \\
$10^{-3}$       & $0.88$ & $1.5$  & $0.29$ & $1.04$ & $0.84$ & $0.91$
                & $2.1$  & $0.50$ & $1.11$ & $0.83$ & $>0.95$ \\
$5\cdot10^{-4}$ & $0.89$ & $3.0$  & $0.53$ & $1.06$ & $0.80$ & $>0.95$
                & $4.1$  & $1.13$ & $1.14$ & $0.72$ & $>0.95$ \\
\hline
\end{tabular}
\end{table}

\subsubsection*{Cost}
The computations were done on a workstation with 16 processor cores and one graphics
processor, which is used only for the training.

One evaluation of either neural model of \Cref{sec:num:darcy} takes about 5
microseconds, against $1.5$ milliseconds for one solution of \cref{eq:darcy} with the
finite element solver, a factor of about 300. The price is the training, which is
done once, before any data are seen: about 20 minutes for each of the two models, and
7 minutes for the model of \Cref{sec:num:bistable}.

A reference posterior takes between half a minute and four minutes with 10 processes,
the longest time for the smallest noise level, and a surrogate posterior between 3
and 25 seconds. Counting the training, the model is therefore faster overall only
when many posteriors are computed: more than about 6 at the smallest noise level,
and between 20 and 55 at the others. The trained model does not depend on the data,
and in the experiments above each model served at least 30 posteriors. The saving is
largest at the smallest noise level, which is also the one at which the surrogate
posterior is least accurate.

The problem is small, and the reference posterior is affordable. The comparison
becomes more favourable to the model as the solver becomes more expensive. This was
not examined here.

The delayed-acceptance scheme of \Cref{rem:DA} was tested for the true field of
\Cref{fig:darcy:fields,fig:darcy:coefficients} at two noise levels, with either model
in the first stage and the finite element solver in the second. The first stage used
the potential $\Phi_\theta$ or the potential of \Cref{rem:aem}. In no case did the
chain produce more effective samples per solution of \cref{eq:darcy} than the
reference chain. The potential of \Cref{rem:aem} gave the better first stage, and the
Galerkin model was the better of the two models. The reason is the efficiency of the
reference sampler. It accepts about half of its proposals, so that little can be
saved by screening them, while every proposal which passes the first stage and is
rejected by the solver costs a solution. For this field the surrogate posteriors are
comparatively far from the reference, and the result may be more favourable for other
fields.

\subsection{Discussion}\label{sec:num:discussion}

The two experiments lead to the same conclusion. The surrogate posterior is
accurate when the error of the neural model at the observations is sufficiently small
relative to the noise. How small depends on the problem. Its error grows with
$\varepsilon/\sigma$, with a factor which increases with the number of observations,
like $\sqrt J$ in the bistable problem. As long as the posterior is close to a
Gaussian, the error appears as a displacement of the mean, while the width is
reproduced, so that the coverage is lost.

This is the dependence on the noise of the bound \cref{eq:thm:ii}, where the model
enters through $\sigma^{-1}\norm{\PtO-\PtO_\theta}{L^2(\gamma;\R^J)}$. The measured
Hellinger distance grows with $\varepsilon/\sigma$ in the same way. The value of
the bound, however, is not informative. In the Darcy problem it could be evaluated
at the two largest noise levels, where it is larger than $70$, while a Hellinger
distance never exceeds one. The reason is the factor $Z(y)^{-1/2}$, which is large
when the data are informative (\Cref{rem:noise}). The experiments therefore support
the scaling of the bound, and not its size. The experiments also show what the bound
does not see: the displacement is governed by the error of the model near the
parameter which generated the data, and not by its average over the prior.

The convergence diagnostics do not reveal the error. When the noise level is
unknown, neither does the fit of the data: the misfit of the model is absorbed in the
estimated noise level, which is overestimated at the smallest noise level of the bistable
problem. When the noise level is known, the size of the residual could serve as a check.
We did not examine this. In the bistable problem the criterion itself is not available
in practice, since $\varepsilon$ is the error at the unknown parameter. A check which
uses the solver is therefore needed, for instance the relative entropy of \Cref{prop:KL},
which requires solutions of the equation only at samples of the surrogate posterior. In
both experiments it is of the order of $0.1$ where the surrogate posterior is accurate,
and larger than $5$ where the coverage is lost. Computed from samples of the surrogate
posterior alone, it is accurate only while the two posteriors overlap, and when they
separate the weights $e^{-D_\theta}$ concentrate on a few samples, which is itself the
warning.

A statistical model of the error recovers the coverage at the price of a wider
posterior, but not the mean (\Cref{rem:aem}). In the Darcy problem the more accurate
of the two models gives the closer posterior, and both show the same dependence on
$\bar\varepsilon/\sigma$. Near the unstable equilibrium of the bistable equation
the
posterior is much narrower, and there the same model fails in the width as well as in
the mean. The accuracy required from the model is thus not uniform over the
parameters.

Finally, the experiments are limited in scope. For the Darcy problem one realisation
of the noise is used for each true field, the number of unknowns and the grid are
small, and the prior is the measure with respect to which the models were trained.
Each model was trained once. The models of the Darcy problem are trained with the
energy, and not with the residual loss of \Cref{Se:4}.

%
%

\section*{Acknowledgments}

The work of G. Arampatzis and S. Katsarakis has received funding from the European
Union's Horizon Europe research and innovation actions under grant agreement
No 101215032 (TURING).

{\small
\bibliographystyle{abbrv}
\bibliography{bibliography}}
\end{document}